%% file: main.tex
\documentclass[10pt,twocolumn,letterpaper]{article}

\usepackage[pagenumbers]{cvpr} 

\input{preamble}

\definecolor{cvprblue}{rgb}{0.21,0.49,0.74}
\usepackage[pagebackref,breaklinks,colorlinks,allcolors=cvprblue]{hyperref}
\usepackage{ragged2e}

\usepackage{algorithm}
\usepackage{algpseudocode}
\algrenewcommand{\algorithmicrequire}{\textbf{Input:}}
\algrenewcommand{\algorithmicensure}{\textbf{Output:}}

\def\paperID{} 
\def\confName{CVPR}
\def\confYear{2026}

\usepackage[normalem]{ulem} 
\definecolor{editgreen}{RGB}{0,135,50}
\definecolor{editred}{RGB}{200,30,30}
\newcommand{\added}[1]{\textcolor{editgreen}{#1}}

\usepackage{booktabs,multirow,graphicx,xcolor}

\definecolor{deltapos}{RGB}{0,110,55}
\definecolor{deltaneg}{RGB}{185,35,35}
\newcommand{\dpos}[1]{\textcolor{deltapos}{\ensuremath{+#1}}}
\newcommand{\dneg}[1]{\textcolor{deltaneg}{\ensuremath{-#1}}}

\title{Mix Once, Learn Together: Budgeted Latent Mixing for One-Shot Federated Learning}

\author{
Ripu~Daman~Singh~Bankawat and Bikash~Santra\\
Indian Institute of Technology Jodhpur, Jodhpur, India\\
{\tt\small bikash@iitj.ac.in}
}

\begin{document}
\maketitle
\input{sec/0_abstract}    
\input{sec/1_intro}
\input{sec/2_relatedworks}
\input{sec/3_method}

\input{sec/4_experiments}
\input{sec/5_conclusion}
{
    \textbf{LLM Usage Statement.}
We used large language models to assist with manuscript editing and initial figure layouts. The authors reviewed all outputs and take full responsibility for the paper's content and correctness.
    
    \small
    \bibliographystyle{ieeenat_fullname}
    \bibliography{main}
}

\clearpage
\input{sec/supplementary-final-inline}


\end{document}

%% file: preamble.tex
\usepackage[normalem]{ulem}

\usepackage{soul}
\usepackage{multirow}
\usepackage{booktabs}
\usepackage{graphicx}

%% file: sec/0_abstract.tex
\begin{abstract}
One-shot federated learning aggregates client information in a single communication round. Compact feature summaries reduce transmission costs but may omit information useful for classification. We propose \textbf{FedLatMix}, a generator-free framework combining budgeted latent mixing with knowledge distillation. Clients train affine classifiers on normalized frozen-encoder features and transmit sampled feature midpoints with classifier parameters. The server generates source-client soft targets and trains a global classifier through confidence-weighted distillation, without public proxy data or synthetic-example optimization. Across six datasets, three CNN encoders, and three heterogeneity levels, FedLatMix achieves the highest mean accuracy in 48 of 54 settings against three statistical baselines. On CIFAR-100 with ResNet-18 under severe heterogeneity, it reaches 67.17\%, exceeding the strongest of these baselines by 10.59 percentage points. Controlled comparisons show that randomized interpolation approaches unmixed-transfer accuracy, while fixed midpoints reduce measured information leakage at an accuracy cost. Non-private FedLatMix remains vulnerable to membership inference; optional differential privacy extensions quantify additional privacy--utility trade-offs.
\end{abstract}

%% file: sec/1_intro.tex
\begin{figure}[t]
    \centering
    \includegraphics[width=0.9\columnwidth]{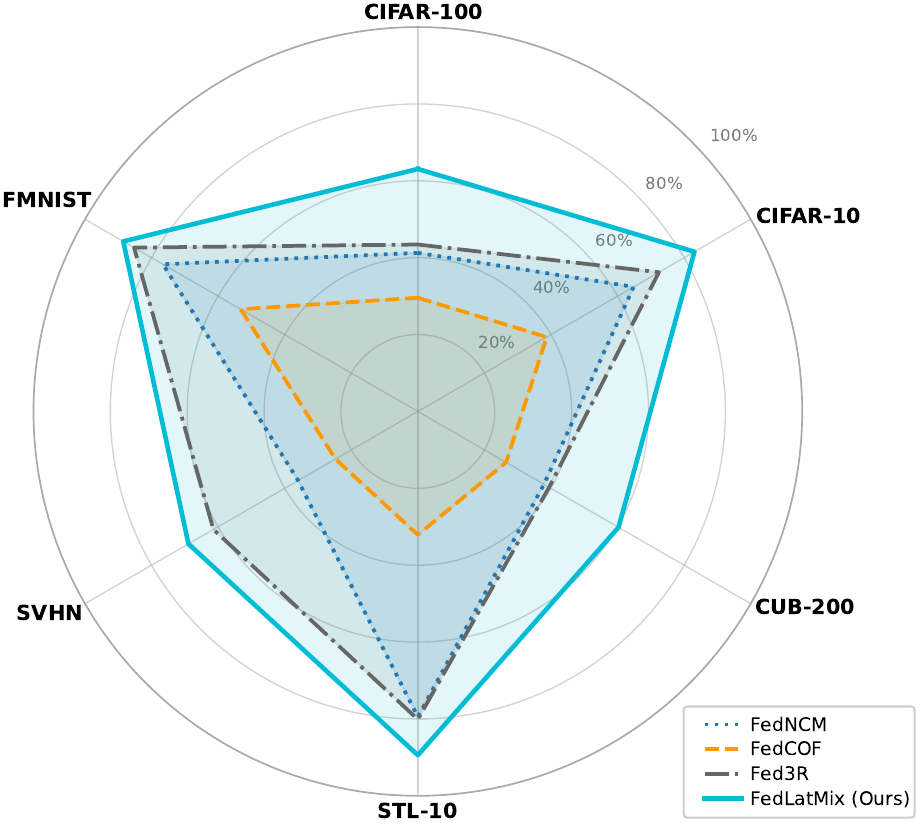}
    \caption{Global test accuracy across six datasets with frozen SqueezeNet, $K=10$, and $\alpha=0.01$. FedLatMix outperforms the three evaluated statistical baselines. Accuracy--communication trade-offs appear in Fig.~\ref{fig:communication_frontier}.}
    \label{fig:teaser}
\end{figure}

\section{Introduction}
\label{sec:intro}

Federated learning (FL) enables collaborative training without centralizing raw client data~\cite{mcmahan2017communication}. Heterogeneous data complicate optimization, while repeated model exchanges increase communication costs. FedProx and SCAFFOLD address heterogeneous optimization but retain iterative communication~\cite{li2020federated,karimireddy2020scaffold}. One-shot federated learning (OFL) limits communication to a single round~\cite{guha2019one}, making the transmitted information central to global performance.

Shared pretrained encoders support OFL through statistical summaries or synthetic features. FedNCM aggregates class means~\cite{legate2023guiding}, Fed3R combines ridge-regression statistics~\cite{fani2024accelerating}, and FedCOF estimates covariances from client means~\cite{goswami2026covariances}. FedPFT transfers parametric feature distributions~\cite{beitollahi2024parametric}, while FALCON learns autoregressive generators for token-based distillation~\cite{liu2026feature}. Statistical summaries support specific classifier objectives but need not capture complete feature distributions; learned synthesis introduces additional optimization. These trade-offs motivate bounded, generator-free feature transfer.
\begin{figure*}[!t]
    \centering
    \includegraphics[width=0.81\textwidth]{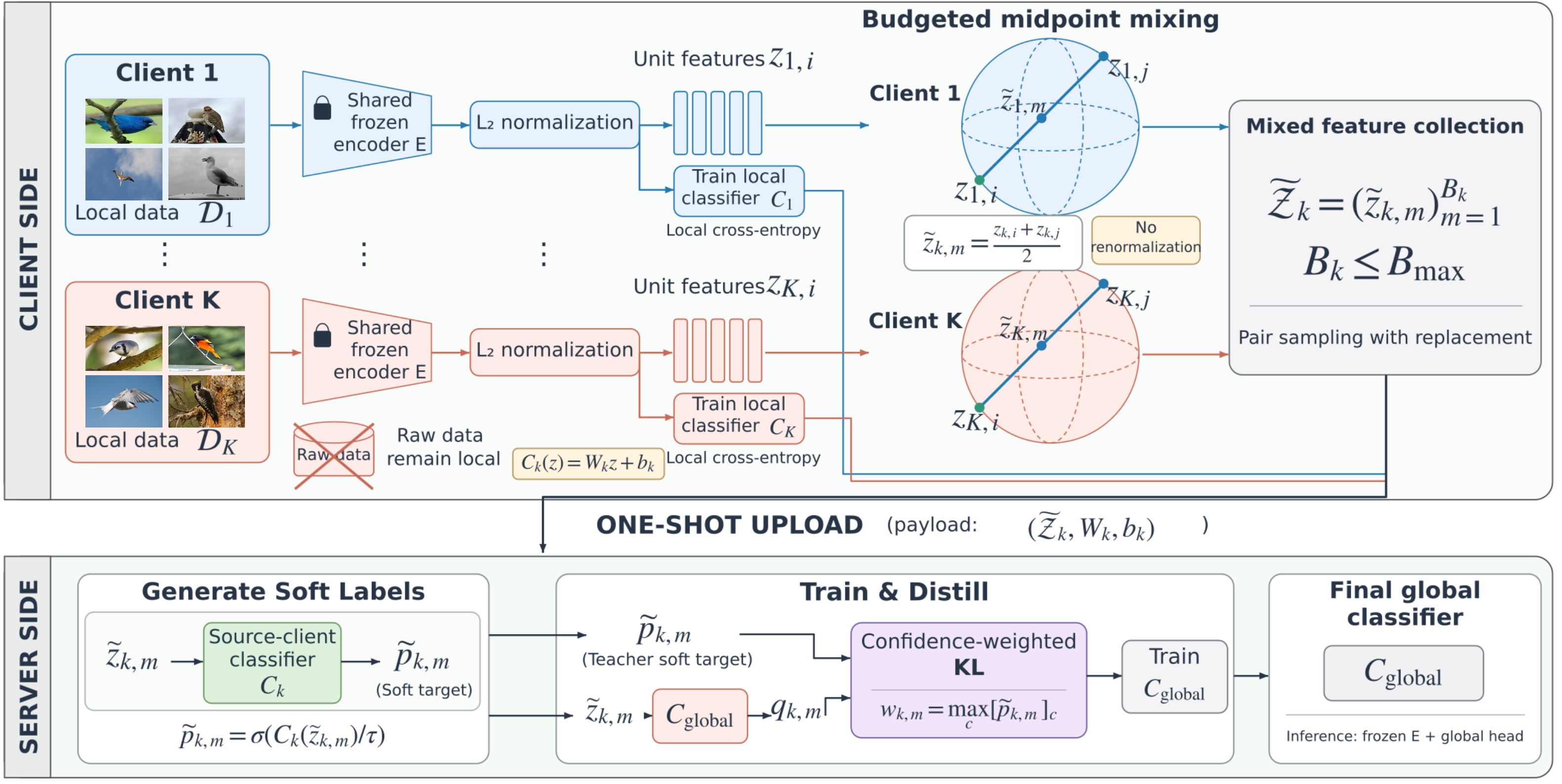}
    \caption{Overview of FedLatMix. \textit{Clients:} A shared frozen encoder $E$ produces unit-normalized features. Each client trains an affine classifier and uploads its parameters, including at most $B_{\max}$ unnormalized feature midpoints, in one round. \textit{Server:} Source-client classifiers generate soft targets and confidence weights for training the $C_{\mathrm{global}}$ (global classifier) through confidence-weighted distillation. Inference uses only $E$ and $C_{\mathrm{global}}$. Example input (bird) images are from the CUB-200~\cite{wah2011caltech} dataset.}
    \label{fig:pipeline}
\end{figure*}


We propose \textbf{FedLatMix}, which combines latent mixing with knowledge distillation. Clients extract unit-normalized features using a shared frozen encoder, train affine classifiers, and transmit at most $B_{\max}$ unnormalized arithmetic midpoints with their classifier parameters. The server generates source-client soft targets and trains a global affine classifier through confidence-weighted distillation~\cite{hinton2015distilling}. No public proxy data or learned generator is required. At equal precision, classifier transmission is cheaper than transmitting soft targets when $B_k>d+1$, where $B_k$ is the mixture count and $d$ the feature dimension.

Across six datasets, three CNN encoders, and three heterogeneity levels, FedLatMix achieves the highest mean accuracy in 48 of 54 settings against three statistical baselines. Fig.~\ref{fig:teaser} shows FedLatMix's efficacy on SqueezeNet. Further experiments include a frozen transformer, close feature-transfer competitors, unmixed controls, budget sweeps, and federation sizes from 5 to 100 clients. Privacy tests reveal residual membership leakage; optional differential privacy (DP) extensions assess the resulting privacy--utility trade-offs. Our main \textbf{contributions} are:
\begin{itemize}
    \item \textbf{Budgeted latent mixing:} A generator-free, one-shot protocol that transfers feature midpoints under a per-client payload cap.
    \item \textbf{Distillation and component analysis:} Source-client distillation with confidence weighting, communication-cost analysis, and controlled comparisons against unmixed transfer.
    \item \textbf{Empirical characterization:} Evaluation across datasets, encoders, and competitors, including communication, computation, federation scaling, and privacy--utility trade-offs.
\end{itemize}

%% file: sec/2_relatedworks.tex
\section{Related Work}
\label{sec:related_work}
\noindent
\textbf{One-Shot Federated Learning.}
FedAvg~\cite{mcmahan2017communication}, FedProx~\cite{li2020federated}, and SCAFFOLD~\cite{karimireddy2020scaffold} require repeated communication, whereas one-shot federated learning aggregates client information in a single round. Beyond early model ensembles~\cite{guha2019one}, DENSE~\cite{zhang2022dense} combines data generation with distillation, and Co-Boosting~\cite{dai2024enhancing} jointly improves synthetic data and ensemble weights. FedSD2C~\cite{zhang2024fedsd2c} transfers synthetic distillates, while FedBiP~\cite{chen2025fedbip} uses personalized latent diffusion. These approaches reduce communication rounds but introduce synthesis costs.

\noindent
\textbf{Federated Learning with Pretrained Features.}
Frozen encoders support classifier learning through feature summaries. FedNCM~\cite{legate2023guiding} aggregates class means; Fed3R and Fed3R-RF~\cite{fani2024accelerating} use ridge-regression statistics with linear and nonlinear random features, respectively. FedCOF~\cite{goswami2026covariances} estimates covariances from client means, while FedCGS~\cite{guan2025capture} uses global feature statistics. FedPFT~\cite{beitollahi2024parametric} transfers Gaussian mixtures for synthetic-feature training, and GH-OFL~\cite{turazza2026gaussian} uses Gaussian statistics for classification and distillation. These summaries support specific objectives but need not capture full feature distributions. FedLatMix instead transfers explicit interpolations and local classifiers, trading additional communication for classification utility.

\noindent
\textbf{Federated Distillation and Feature Mixing.}
Knowledge distillation~\cite{hinton2015distilling} transfers client predictions to a global model. FedMD~\cite{li2019fedmd} uses public data, while FedGen~\cite{zhu2021data} and FedFTG~\cite{zhang2022fine} use generators. FALCON~\cite{liu2026feature} transmits autoregressively generated token sequences with local classifiers for server-side distillation. MixUp~\cite{zhang2017mixup} and Manifold MixUp~\cite{verma2019manifold} interpolate inputs and hidden features; FedMix~\cite{yoon2021fedmix} uses shared averaged data. InstaHide~\cite{huang2020instahide} explores instance mixing, but subsequent attacks expose its privacy limitations~\cite{carlini2021private}. 
FedLatMix offers budgeted, generator-free feature mixing with an evaluated accuracy--computation--communication trade-off. Mixing alone provides no formal privacy guarantee.

%% file: sec/3_method.tex

\section{Methodology}
\label{sec:methodology}

\noindent\textbf{Problem formulation and overview.}
We consider $K$ clients, each holding a private dataset $\mathcal{D}_k=\{(x_{k,i},y_{k,i})\}_{i=1}^{N_k}$ of $N_k\geq1$ images $x_{k,i}\in\mathcal{X}$ with labels $y_{k,i}\in\{1,\ldots,C\}$, where $C$ is the total number of classes. Clients share a global class ordering but may observe different class subsets and non-independent and identically distributed (non-IID) distributions. We study one-shot federated learning (OFL): given a shared pretrained encoder, each client uploads a single payload while keeping the raw inputs local. Our goal is to learn a global classifier with a bounded number of transmitted mixtures per client.

FedLatMix has three stages (Fig.~\ref{fig:pipeline}): clients extract normalized features and train affine classifiers; upload bounded collections of latent midpoints with classifier parameters; and the server generates source-client soft targets to train a global affine classifier through confidence-weighted distillation. No auxiliary server dataset is required.

\subsection{Local Feature Extraction and Classification}
\label{sec:local_training}

All clients use the same frozen pretrained encoder $E:\mathcal{X}\rightarrow\mathbb{R}^{d}$ and the same input preprocessing. For each local input, client $k$ computes the $d$-dimensional unit-normalized representation
\begin{equation} z_{k,i}=\frac{E(x_{k,i})}{\|E(x_{k,i})\|_2}, \qquad i=1,\ldots,N_k, \label{eq:latent_normalization} \end{equation}
assuming $E(x_{k,i})\neq0$. The encoder remains fixed throughout local training and server-side distillation.

With these normalized features, client $k$ trains an affine classifier $C_k:\mathbb{R}^{d}\rightarrow\mathbb{R}^{C}$, defined as
\begin{equation} C_k(z)=W_kz+b_k, \qquad W_k\in\mathbb{R}^{C\times d}, \quad b_k\in\mathbb{R}^{C}, \label{eq:local_classifier} \end{equation}
where $C_k(z)$ denotes the vector of class logits. Let $\sigma$ denote the softmax function and $[u]_c$ denote the $c$th component of a vector $u$. The local classifier parameters are optimized using the cross-entropy objective
\begin{equation} \mathcal{L}_{\mathrm{local}}^{(k)}=-\frac{1}{N_k}\sum_{i=1}^{N_k}\log\left[\sigma\!\left(C_k(z_{k,i})\right)\right]_{y_{k,i}}. \label{eq:local_training_loss} \end{equation}

\subsection{Budgeted Latent Midpoint Mixing}
\label{sec:latent_mixing}

\noindent\textbf{Payload budget.}
Let $B_{\max}\geq1$ be an integer specifying the maximum number of mixed features transmitted per client. Client $k$ has $M_k=\binom{N_k}{2}=N_k(N_k-1)/2$ distinct unordered index pairs. Its mixing budget is
\begin{equation}
    B_k=\min\!\left\{B_{\max},\left\lfloor\gamma M_k\right\rfloor\right\},
    \qquad \gamma\in(0,1),
    \label{eq:dynamic_budget}
\end{equation}
where $\gamma$ controls the number of generated mixtures relative to $M_k$. We use $\gamma=0.05$ by default, generating $\lfloor0.05M_k\rfloor$ mixtures before applying the cap. Because pairs are sampled with replacement across draws, this budget specifies the number of sampling draws rather than the number of distinct pairs selected. The rule adapts the payload size to the local dataset size while ensuring $B_k\leq B_{\max}$. It gives $B_k=0$ whenever $\gamma M_k<1$. In particular, when $\gamma=0.05$, clients with $N_k\leq6$ have $M_k\leq15$ and therefore generate no mixed features. Such clients contribute no examples to server-side distillation.

\noindent\textbf{Pair sampling and mixing.}
For each draw $m=1,\ldots,B_k$, client $k$ independently samples $(i,j)$ uniformly from $\{(i,j):1\leq i<j\leq N_k\}$, omitting the indices' dependence on $k,m$ for brevity. Sampling is class-agnostic, permitting within- and between-class pairs, and uses replacement across draws, retaining duplicates as separate payload entries. It requires $\mathcal{O}(1)$ auxiliary memory per draw without tracking previous pairs or enumerating candidates. For $B_k>0$, the expected duplicate fraction is at most $(B_k-1)/(2M_k)\leq\gamma/2$: $2.5\%$ at $\gamma=0.05$, versus $0.05\%$ observed on CIFAR-100. Section (Sec.)~\ref{subsec:ablations} compares pair-selection policies and finds comparable accuracy without replacement.

For a mixing coefficient $\lambda\in(0,1)$, the mixed feature is
\begin{equation}
    \widetilde{z}_{k,m}
    =\lambda z_{k,i}+(1-\lambda)z_{k,j}.
    \label{eq:latent_mixup}
\end{equation}
By default, $\lambda=\frac{1}{2}$ produces arithmetic midpoints without renormalization; alternative fixed and random coefficients are evaluated in Sec.~\ref{subsec:ablations}. The $M_k$ candidate pairs can yield new representations within the local features' convex hull, although different pairs may produce identical mixtures. Ground-truth labels are not interpolated; the server generates soft targets using the source-client classifier.

\noindent\textbf{Geometry and affine-logit consistency.}
For a sampled pair $(i,j)$ and the default mixing coefficient $\lambda=\frac{1}{2}$, the unit-normalized endpoint features yield
\begin{equation}
\begin{aligned}
    \|\widetilde{z}_{k,m}\|_2^2
    =\frac{1+z_{k,i}^\top z_{k,j}}{2}
    =\cos^2\!\left(\frac{\theta_{ij}}{2}\right)\leq1,
\end{aligned}
\label{eq:midpoint_norm}
\end{equation}
where $\theta_{ij}\in[0,\pi]$ is the angle between $z_{k,i}$ and $z_{k,j}$. Midpoints lie strictly inside the unit ball unless the endpoint features coincide. They are not renormalized after mixing. 
Since $C_k$ is affine, midpoint logits satisfy
\begin{equation}
    C_k(\widetilde{z}_{k,m})
    =\frac{1}{2}C_k(z_{k,i})
    +\frac{1}{2}C_k(z_{k,j}).
    \label{eq:logit_linearity}
\end{equation}
Softmax nonlinearity prevents an equivalent probability-averaging identity. Greater angular separation reduces midpoint norms (see \eqref{eq:midpoint_norm}), potentially softening predictions and lowering confidence weights when class-logit differences shrink. However, this depends on feature direction, classifier weights, and bias; geometric contraction alone does not guarantee uncertainty-aware regularization.

\noindent\textbf{Client payload.}
Client $k$ uploads $\widetilde{\mathcal{Z}}_k=(\widetilde{z}_{k,m})_{m=1}^{B_k}$ and trained classifier parameters $(W_k,b_k)$, retaining duplicate mixtures but excluding raw inputs, ground-truth labels, and source indices. The budget controls communication without guaranteeing privacy. We evaluate leakage in Sec.~\ref{subsec:privacy} and introduce a DP extension after server-side distillation.

\subsection{Server-Side Soft-Target Reconstruction and Distillation}
\label{sec:server_distillation}

\noindent\textbf{Soft-target reconstruction.}
For each received feature $\widetilde{z}_{k,m}$, the server generates its target using the source-client classifier:
\begin{equation}
    \widetilde{p}_{k,m}
    =\sigma\!\left(\frac{C_k(\widetilde{z}_{k,m})}{\tau}\right),
    \qquad \tau>0,
    \label{eq:teacher_soft_label}
\end{equation}
where $\tau$ is the common teacher--student distillation temperature. The source teacher has trained on the underlying features, whereas other clients may lack the endpoint classes. Sec.~\ref{subsec:ablations} compares source-client and ensemble targets. Teachers and targets remain fixed during server training. With $B=\sum_{k=1}^{K}B_k>0$, the server constructs
\begin{equation}
    \widetilde{\mathcal{D}}_{\mathrm{global}}
    =
    \bigl((\widetilde{z}_{k,m},\widetilde{p}_{k,m})\bigr)_{
    \substack{k=1,\ldots,K\\m=1,\ldots,B_k}}.
    \label{eq:global_distillation_dataset}
\end{equation}
This indexed collection retains duplicates; clients with $B_k=0$ contribute no entries.

\noindent\textbf{Confidence-weighted objective.}
The server trains the affine student $C_{\mathrm{global}}(z)=W_{\mathrm{global}}z+b_{\mathrm{global}}$, with $W_{\mathrm{global}}\in\mathbb{R}^{C\times d}$ and $b_{\mathrm{global}}\in\mathbb{R}^{C}$, using fixed source-client teachers. For each indexed pair $(\widetilde{z}_{k,m},\widetilde{p}_{k,m})$ in $\widetilde{\mathcal{D}}_{\mathrm{global}}$, its prediction is
\begin{equation}
    q_{k,m}
    =\sigma\!\left(\frac{C_{\mathrm{global}}(\widetilde{z}_{k,m})}{\tau}\right).
    \label{eq:student_soft_label}
\end{equation}
The fixed teacher-confidence weight is
\begin{equation}
    w_{k,m}
    =\max_{c\in\{1,\ldots,C\}}[\widetilde{p}_{k,m}]_c
    \in[1/C,1].
    \label{eq:confidence_weight}
\end{equation}
This maximum probability is a heuristic score, not a calibrated correctness estimate. The server minimizes
\begin{equation}
    \mathcal{L}_{\mathrm{server}}
    =\frac{\tau^2}{B}
    \sum_{k=1}^{K}\sum_{m=1}^{B_k}
    w_{k,m}D_{\mathrm{KL}}\!\left(
    \widetilde{p}_{k,m}\,\middle\|\,q_{k,m}
    \right),
    \label{eq:server_distillation_loss}
\end{equation}
where $D_{\mathrm{KL}}(p\|q)=\sum_c p_c\log(p_c/q_c)$ and $\tau^2$ follows standard distillation~\cite{hinton2015distilling}. Higher-confidence targets receive greater weight. Normalization uses the payload count $B$, not total confidence or client count; client $k$ therefore receives aggregate weight proportional to $\sum_m w_{k,m}$, reflecting both mixture count and teacher confidence. Algorithm 1 in the Supplementary summarizes the training pipeline.

\noindent\textbf{Differential privacy extension.}
We evaluate optional client-side privatization while retaining \eqref{eq:server_distillation_loss}, assuming a public encoder fixed independently of private data. Under replace-one adjacency, the sensitivity of a fixed midpoint is
\begin{equation}
    \Delta_2^{\mathrm{mid}}
    =\sup_{z,z'\in\mathbb{S}^{d-1}}
    \left\|\frac{z-z'}{2}\right\|_2
    =1,
    \label{eq:dp_sensitivity}
\end{equation}
compared with $\Delta_2^{\mathrm{unmix}}=2$ for an unmixed unit feature. Full-payload protection additionally requires accounting for classifier training and repeated record participation.

\textit{Feature-level input perturbation} independently perturbs each embedding once as $z_{k,i}^{\mathrm{dp}}=\mathrm{proj}_{\mathbb{S}^{d-1}}(z_{k,i}+\eta_i)$, with $\eta_i\sim\mathcal{N}(0,\sigma_{\mathrm{in}}^2I_d)$. Noise calibrated to sensitivity $2$ provides $(\varepsilon,\delta)$-local DP per feature. Here, $\varepsilon$ controls the privacy-loss bound, and $\delta$ is the additive slack in the DP guarantee. Training and mixing using only these privatized embeddings incur no additional feature-privacy cost by post-processing, with labels and dataset sizes fixed. Labels remain unprotected.

\textit{Record-level joint privatization} combines per-example clipping and Gaussian noise in DP-SGD teacher training with Gaussian midpoint perturbation, followed by projection onto a sphere of public radius $1/\sqrt{2}$. We compose both mechanisms using R\'enyi DP~\cite{mironov2019r}. Each mixture samples two distinct records with inclusion probability $\rho_k=2/N_k$; amplification uses a fixed-size without-replacement bound under replace-one adjacency~\cite{wang2019subsampled}, not a Poisson bound based solely on $\rho_k$. Once the joint payload satisfies $(\varepsilon,\delta)$-DP, server processing preserves this guarantee. Supplementary (Suppl.) Sec.~S2 details the mechanisms and accounting; Sec.~\ref{subsec:privacy} reports privacy--utility results.

\noindent\textbf{Inference.}
For a test image $x$ with $E(x)\neq0$, the model computes $z(x)=E(x)/\|E(x)\|_2$ and predicts
\begin{equation}
\begin{aligned}
    p_{\mathrm{global}}(y=c\mid x)
    &=\left[\sigma\!\left(C_{\mathrm{global}}(z(x))\right)\right]_c,\\
    \widehat{y}(x)
    &=\operatorname*{arg\,max}_{c\in\{1,\ldots,C\}}
    p_{\mathrm{global}}(y=c\mid x).
\end{aligned}
\label{eq:global_inference}
\end{equation}
Inference uses only the frozen encoder and global classifier at unit temperature.

\definecolor{deltapos}{RGB}{0,110,55}
\definecolor{deltaneg}{RGB}{185,35,35}

\begin{table*}[t]
\centering
\caption{Test accuracy (\%, mean $\pm$ SD over three runs) across six datasets, three encoders, and three Dirichlet settings ($K=10$, FedLatMix $B_{\max}=8000$). Best and second-best means are \textbf{bold} and \underline{underlined}. $\Delta$ is FedLatMix minus the strongest baseline in percentage points: \textcolor{deltapos}{green} for gains and \textcolor{deltaneg}{red} for losses.}
\label{tab:main_results}
\renewcommand{\arraystretch}{1.05}
\resizebox{\textwidth}{!}{%
\begin{tabular}{cl|ccc|ccc|ccc}
\toprule
& & \multicolumn{3}{c|}{SqueezeNet} & \multicolumn{3}{c|}{ResNet-18} & \multicolumn{3}{c}{MobileNet} \\
& \multicolumn{1}{c|}{Method} & $\alpha=0.01$ & $\alpha=0.05$ & $\alpha=0.10$ & $\alpha=0.01$ & $\alpha=0.05$ & $\alpha=0.10$ & $\alpha=0.01$ & $\alpha=0.05$ & $\alpha=0.10$ \\
\midrule
\multirow{5}{*}{\rotatebox{90}{\textbf{CIFAR-100}}}
& FedNCM \cite{legate2023guiding} & 41.35$\pm$0.00 & 41.35$\pm$0.00 & 41.35$\pm$0.00 & 53.97$\pm$0.00 & 53.97$\pm$0.00 & 53.97$\pm$0.00 & 55.86$\pm$0.00 & 55.86$\pm$0.00 & 55.86$\pm$0.00 \\
& Fed3R \cite{fani2024accelerating} & \underline{43.43$\pm$0.00} & 43.42$\pm$0.01 & 43.43$\pm$0.00 & 53.09$\pm$0.00 & 53.09$\pm$0.00 & 53.09$\pm$0.00 & 53.17$\pm$0.00 & 53.16$\pm$0.00 & 53.17$\pm$0.00 \\
& FedCOF \cite{goswami2026covariances} & 29.58$\pm$1.89 & \underline{44.89$\pm$0.81} & \underline{48.55$\pm$0.69} & \underline{56.58$\pm$0.57} & \underline{58.04$\pm$0.24} & \underline{59.26$\pm$0.17} & \underline{57.24$\pm$0.31} & \underline{58.97$\pm$0.27} & \underline{59.78$\pm$0.06} \\
& \textbf{FedLatMix (Ours)} & \textbf{63.09$\pm$0.19} & \textbf{63.31$\pm$0.16} & \textbf{63.40$\pm$0.11} & \textbf{67.17$\pm$0.22} & \textbf{67.55$\pm$0.06} & \textbf{67.70$\pm$0.09} & \textbf{67.91$\pm$0.19} & \textbf{68.32$\pm$0.22} & \textbf{68.63$\pm$0.18} \\ \cline{2-11}
& $\Delta$ & \dpos{19.66} & \dpos{18.42} & \dpos{14.85} & \dpos{10.59} & \dpos{9.51} & \dpos{8.44} & \dpos{10.67} & \dpos{9.35} & \dpos{8.85} \\
\midrule
\multirow{5}{*}{\rotatebox{90}{\textbf{CIFAR-10}}}
& FedNCM \cite{legate2023guiding} & 65.40$\pm$0.00 & 65.40$\pm$0.00 & 65.40$\pm$0.00 & 77.70$\pm$0.00 & 77.70$\pm$0.00 & 77.70$\pm$0.00 & \underline{78.44$\pm$0.00} & 78.44$\pm$0.00 & \underline{78.44$\pm$0.00} \\
& Fed3R \cite{fani2024accelerating} & \underline{72.42$\pm$0.01} & \underline{72.42$\pm$0.01} & \underline{72.42$\pm$0.00} & 76.01$\pm$0.00 & 76.00$\pm$0.00 & 76.00$\pm$0.00 & 76.25$\pm$0.01 & 76.25$\pm$0.01 & 76.24$\pm$0.00 \\
& FedCOF \cite{goswami2026covariances} & 38.71$\pm$4.86 & 55.03$\pm$2.41 & 59.51$\pm$1.36 & \underline{77.86$\pm$0.31} & \underline{77.92$\pm$0.25} & \underline{77.86$\pm$0.58} & 78.23$\pm$0.20 & \underline{78.52$\pm$0.41} & 78.25$\pm$0.38 \\
& \textbf{FedLatMix (Ours)} & \textbf{83.09$\pm$0.53} & \textbf{83.27$\pm$0.94} & \textbf{83.82$\pm$0.64} & \textbf{86.01$\pm$0.26} & \textbf{85.92$\pm$0.32} & \textbf{86.51$\pm$0.55} & \textbf{86.52$\pm$0.21} & \textbf{86.64$\pm$0.42} & \textbf{86.99$\pm$0.40} \\ \cline{2-11}
& $\Delta$ & \dpos{10.67} & \dpos{10.85} & \dpos{11.40} & \dpos{8.15} & \dpos{8.00} & \dpos{8.65} & \added{\dpos{8.08}} & \dpos{8.12} & \added{\dpos{8.55}} \\
\midrule
\multirow{5}{*}{\rotatebox{90}{\textbf{CUB-200}}}
& FedNCM \cite{legate2023guiding} & \underline{44.56$\pm$0.00} & \underline{44.56$\pm$0.00} & 44.56$\pm$0.00 & \underline{59.99$\pm$0.00} & \underline{59.99$\pm$0.00} & \underline{59.99$\pm$0.00} & \underline{64.60$\pm$0.00} & \underline{64.60$\pm$0.00} & \underline{64.60$\pm$0.00} \\
& Fed3R \cite{fani2024accelerating} & 39.44$\pm$0.00 & 39.44$\pm$0.00 & 39.44$\pm$0.00 & 46.88$\pm$0.00 & 46.88$\pm$0.00 & 46.88$\pm$0.00 & 46.80$\pm$0.01 & 46.81$\pm$0.01 & 46.80$\pm$0.01 \\
& FedCOF \cite{goswami2026covariances} & 26.51$\pm$2.35 & 41.08$\pm$0.81 & \underline{45.68$\pm$0.44} & 55.28$\pm$0.45 & 55.59$\pm$0.43 & 56.67$\pm$0.32 & 59.32$\pm$0.25 & 60.06$\pm$0.54 & 61.05$\pm$0.04 \\
& \textbf{FedLatMix (Ours)} & \textbf{60.29$\pm$0.37} & \textbf{60.56$\pm$0.17} & \textbf{60.56$\pm$0.22} & \textbf{65.70$\pm$0.61} & \textbf{65.82$\pm$0.13} & \textbf{66.24$\pm$0.17} & \textbf{68.35$\pm$0.20} & \textbf{68.60$\pm$0.12} & \textbf{68.47$\pm$0.18} \\ \cline{2-11}
& $\Delta$ & \added{\dpos{15.73}} & \added{\dpos{16.00}} & \dpos{14.88} & \added{\dpos{5.71}} & \added{\dpos{5.83}} & \added{\dpos{6.25}} & \added{\dpos{3.75}} & \added{\dpos{4.00}} & \added{\dpos{3.87}} \\
\midrule
\multirow{5}{*}{\rotatebox{90}{\textbf{STL-10}}}
& FedNCM \cite{legate2023guiding} & \underline{80.15$\pm$0.00} & \underline{80.15$\pm$0.00} & \underline{80.15$\pm$0.00} & \underline{92.94$\pm$0.00} & \underline{92.94$\pm$0.00} & \underline{92.94$\pm$0.00} & 92.11$\pm$0.00 & 92.11$\pm$0.00 & 92.11$\pm$0.00 \\
& Fed3R \cite{fani2024accelerating} & 80.11$\pm$0.00 & 80.11$\pm$0.00 & 80.11$\pm$0.00 & 88.60$\pm$0.00 & 88.60$\pm$0.00 & 88.60$\pm$0.00 & 84.93$\pm$0.01 & 84.94$\pm$0.00 & 84.94$\pm$0.00 \\
& FedCOF \cite{goswami2026covariances} & 32.10$\pm$14.07 & 64.14$\pm$3.70 & 67.94$\pm$1.81 & 92.90$\pm$0.16 & 92.53$\pm$0.31 & 92.37$\pm$0.10 & \underline{92.12$\pm$0.10} & \underline{92.15$\pm$0.38} & \underline{92.26$\pm$0.29} \\
& \textbf{FedLatMix (Ours)} & \textbf{89.42$\pm$0.37} & \textbf{89.55$\pm$0.18} & \textbf{89.85$\pm$0.31} & \textbf{95.00$\pm$0.08} & \textbf{95.02$\pm$0.10} & \textbf{94.85$\pm$0.18} & \textbf{94.52$\pm$0.17} & \textbf{94.49$\pm$0.30} & \textbf{94.64$\pm$0.11} \\ \cline{2-11}
& $\Delta$ & \added{\dpos{9.27}} & \added{\dpos{9.40}} & \added{\dpos{9.70}} & \added{\dpos{2.06}} & \added{\dpos{2.08}} & \added{\dpos{1.91}} & \dpos{2.40} & \dpos{2.34} & \dpos{2.38} \\
\midrule
\multirow{5}{*}{\rotatebox{90}{\textbf{SVHN}}}
& FedNCM \cite{legate2023guiding} & 38.64$\pm$0.00 & 38.64$\pm$0.00 & 38.64$\pm$0.00 & 34.58$\pm$0.00 & 34.58$\pm$0.00 & 34.58$\pm$0.00 & 34.81$\pm$0.00 & 34.81$\pm$0.00 & 34.81$\pm$0.00 \\
& Fed3R \cite{fani2024accelerating} & \underline{61.41$\pm$0.00} & \underline{61.40$\pm$0.00} & \underline{61.41$\pm$0.01} & \textbf{67.61$\pm$0.00} & \textbf{67.61$\pm$0.00} & \textbf{67.61$\pm$0.00} & \textbf{70.88$\pm$0.00} & \textbf{70.89$\pm$0.00} & \textbf{70.89$\pm$0.00} \\
& FedCOF \cite{goswami2026covariances} & 24.76$\pm$1.44 & 28.79$\pm$2.99 & 34.01$\pm$0.35 & 41.14$\pm$1.24 & 41.59$\pm$0.30 & 44.10$\pm$0.65 & 41.97$\pm$0.76 & 42.04$\pm$0.52 & 43.78$\pm$0.90 \\
& \textbf{FedLatMix (Ours)} & \textbf{68.91$\pm$0.42} & \textbf{69.50$\pm$0.45} & \textbf{69.56$\pm$0.99} & \underline{61.19$\pm$0.78} & \underline{61.78$\pm$0.73} & \underline{61.72$\pm$0.49} & \underline{62.96$\pm$0.34} & \underline{63.42$\pm$0.42} & \underline{63.55$\pm$0.78} \\ \cline{2-11}
& $\Delta$ & \dpos{7.50} & \dpos{8.10} & \dpos{8.15} & \dneg{6.42} & \dneg{5.83} & \dneg{5.89} & \dneg{7.92} & \dneg{7.47} & \dneg{7.34} \\
\midrule
\multirow{5}{*}{\rotatebox{90}{\textbf{FMNIST}}}
& FedNCM \cite{legate2023guiding} & 76.99$\pm$0.00 & 76.99$\pm$0.00 & 76.99$\pm$0.00 & 78.69$\pm$0.00 & 78.69$\pm$0.00 & 78.69$\pm$0.00 & 79.86$\pm$0.00 & 79.86$\pm$0.00 & 79.86$\pm$0.00 \\
& Fed3R \cite{fani2024accelerating} & \underline{85.25$\pm$0.01} & \underline{85.25$\pm$0.00} & \underline{85.25$\pm$0.00} & \underline{86.95$\pm$0.00} & \underline{86.95$\pm$0.00} & \underline{86.95$\pm$0.00} & \underline{88.40$\pm$0.00} & \underline{88.40$\pm$0.00} & \underline{88.40$\pm$0.00} \\
& FedCOF \cite{goswami2026covariances} & 53.21$\pm$6.42 & 70.41$\pm$1.18 & 72.87$\pm$2.19 & 78.05$\pm$0.51 & 78.74$\pm$0.38 & 78.98$\pm$0.86 & 79.43$\pm$0.25 & 79.50$\pm$0.39 & 79.58$\pm$0.18 \\
& \textbf{FedLatMix (Ours)} & \textbf{88.49$\pm$0.44} & \textbf{88.83$\pm$0.42} & \textbf{88.98$\pm$0.45} & \textbf{87.60$\pm$0.51} & \textbf{88.11$\pm$0.27} & \textbf{88.48$\pm$0.38} & \textbf{89.17$\pm$0.44} & \textbf{89.59$\pm$0.20} & \textbf{89.70$\pm$0.40} \\ \cline{2-11}
& $\Delta$ & \dpos{3.24} & \dpos{3.58} & \dpos{3.73} & \dpos{0.65} & \dpos{1.16} & \dpos{1.53} & \dpos{0.77} & \dpos{1.19} & \dpos{1.30} \\
\bottomrule
\end{tabular}%
}
\end{table*}

\subsection{Communication Cost}
\label{sec:communication}

Excluding metadata and encoder distribution, client $k$ transmits $B_kd$ feature scalars and $C(d+1)$ classifier scalars. At $s$ bits per scalar,
\begin{equation}
\begin{aligned}
    S_k &= s\left[B_kd+C(d+1)\right]\\
        &\leq s\left[B_{\max}d+C(d+1)\right].
\end{aligned}
\label{eq:communication_cost}
\end{equation}
Total uplink is $\sum_{k=1}^{K}S_k$. Transmitting soft targets instead requires $B_kC$ additional scalars in addition to the same features. Classifier transmission is therefore cheaper, equal, or costlier when $B_k>d+1$, $B_k=d+1$, or $B_k<d+1$, respectively. Suppl. Sec. S3 reports analytical and measured payload sizes.

\noindent\textbf{Privacy considerations.}
Mixed features and targets may leak reconstruction or sensitive-attribute information. Sending classifiers retains this exposure and permits additional queries; its benefit is conditional communication savings, not privacy. Unperturbed mixing provides no formal guarantee. Record-level DP requires joint accounting of classifier training and feature release, beyond ~\eqref{eq:dp_sensitivity}. Sec.~\ref{subsec:privacy} evaluates privacy--utility trade-offs; Suppl. Sec.~S2 details the mechanisms and accounting.

%% file: sec/4_experiments.tex
\begin{table*}[t]
\centering
\caption{Expanded CIFAR-100/ResNet-18 comparison ($K=10$, $\alpha=0.01$): accuracy (mean $\pm$ SD over three paired runs), total uplink (MiB), and runtime. Client time averages wall-clock time across clients, excluding frozen-encoder extraction. With $\min_k N_k=2875$, all evaluated caps satisfy $B_k=B_{\max}$ under ~\eqref{eq:dynamic_budget}. Setup details and CUB-200/SVHN results appear in Suppl. Sec.~S4.}
\label{tab:expanded_comparison}
\small
\setlength{\tabcolsep}{5pt}
\renewcommand{\arraystretch}{1.08}
\resizebox{0.92\textwidth}{!}{%
\begin{tabular}{lcccc}
\toprule
Method & Accuracy (\%) & Total uplink (MiB) & Client time (s) & Server time (s) \\
\midrule
FedNCM~\cite{legate2023guiding} & $53.97\pm0.00$ & $0.43$ & $0.39$ & $0.04$ \\
Fed3R (row-$\ell_2$ cosine head, $\lambda_{\mathrm{reg}}=1$)~\cite{fani2024accelerating} & $63.88\pm0.00$ & $6.96$ & $<0.01$ & $0.03$ \\
Fed3R-RF ($D=2048$ / $4096$)~\cite{fani2024accelerating} & $65.53\pm0.06$ / $67.34\pm0.08$ & $87.85$ / $335.70$ & $<0.01$ / $0.01$ & $0.02$ / $0.05$ \\
FedCOF (standard means-only, $M = 1 / 2$, tuned $\lambda_{\mathrm{reg}}$) [9] & $56.58 \pm 0.57 / 58.19 \pm 0.26$ & 0.43 / 0.73 & 0.19 / 0.91 & 1.13 / 0.89 \\
FedCOF-FullCov (modified full-cov, $M=1$, $\lambda_{\mathrm{reg}}=0.1$)~\cite{goswami2026covariances} & $35.28\pm0.64$ & $111.15$ & $0.10$ & $1.47$ \\
FedCOF-FullCov (modified full-cov, $M=2$, $\lambda_{\mathrm{reg}}=0.1$)~\cite{goswami2026covariances} & $37.50\pm0.22$ & $111.43$ & $1.22$ & $1.38$ \\
FedCGS~\cite{guan2025capture} & $54.89\pm0.00$ & $111.15$ & $0.18$ & $0.02$ \\
GH-OFL (closed-form Mahalanobis / synth.\ Gaussian KD)~\cite{turazza2026gaussian} & $54.61\pm0.00$ / $42.93\pm0.23$ & $111.15$ / $111.15$ & $0.01$ / $0.01$  & $0.05$ / $0.88$ \\
FedPFT (diagonal / full covariance)~\cite{beitollahi2024parametric} & $57.58\pm0.14$ / $62.37\pm0.13$ & $0.86$ / $111.15$ & $0.12$ / $0.17$ & $0.74$ / $0.67$ \\
FALCON (multi-scale AR transformer)~\cite{liu2026feature} & $51.18\pm1.90$ & $158.21$ & $3.78$ & $3.14$ \\
\midrule
One-round local-head averaging & $25.16\pm1.50$ & $1.96$ & $0.44$ & $<0.01$ \\
Local-teacher ensemble & $36.89\pm0.57$ & $1.96$ & $0.44$ & $0.01$ \\
Head-only FedAvg ($R=100$, $E=1$ / $10$) & $28.35\pm5.57$ / $47.31\pm2.58$ & $195.69$ & $1.05$ / $1.55$ & $0.23$ / $0.28$ \\
Unmixed features + local head ($B_{\max}=8000$)$^\ddagger$ & $67.55\pm0.25$ & $158.21$ & $0.45$ & $3.20$ \\
Unmixed features + true labels ($B_{\max}=8000$)$^\dagger$ & $67.39\pm0.06$ & $156.56$ & $<0.01$ & $1.66$ \\
\midrule
\textbf{FedLatMix ($B_{\max}=500$)} & $55.24\pm1.05$ & $11.72$ & $0.46$ & $0.22$ \\
\textbf{FedLatMix ($B_{\max}=1000$)} & $59.78\pm0.71$ & $21.49$ & $0.47$ & $0.49$ \\
\textbf{FedLatMix ($B_{\max}=4000$)} & $64.84\pm0.39$ & $80.08$ & $0.46$ & $1.70$ \\
\textbf{FedLatMix ($B_{\max}=8000$, $\lambda=0.5$, 80-ep / 250-ep)} & $65.81\pm0.36$ / $67.17\pm0.34$ & $158.21$ & $0.44$ & $3.13$ \\
\textbf{FedLatMix ($B_{\max}=8000$, $\lambda\sim\mathrm{Beta}(0.5,0.5)$)} & $67.52\pm0.15$ & $158.21$ & $0.44$ & $3.13$ \\
\midrule
Centralized linear probe (non-federated reference) & $68.65\pm0.13$ & --- & --- & $1.16$ \\
\bottomrule
\multicolumn{5}{l}{\footnotesize $^\dagger$Diagnostic control with ground-truth label disclosure. $^\ddagger$Server reconstructs teacher targets from $(W_k,b_k)$ ($186.77$~MiB if 100-D targets are sent explicitly); when $B_k > N_k$,} \\
\multicolumn{5}{l}{\footnotesize unmixed features are sampled with replacement to match the 8,000-vector distillation budget.}
\end{tabular}%
}
\end{table*}

\section{Experiments}
\label{sec:experiments}

\noindent\textbf{Datasets and partitions.}
We evaluate FedLatMix on CIFAR-10/100~\cite{krizhevsky2009learning}, STL-10~\cite{coates2011analysis}, SVHN~\cite{netzer2011reading}, FashionMNIST (FMNIST)~\cite{xiao2017fashion}, and CUB-200~\cite{wah2011caltech} with $K=10$ clients (default) and Dirichlet label partitions at $\alpha\in\{0.01,0.05,0.10\}$; smaller $\alpha$ increases heterogeneity. Methods share partitions, preprocessing, and held-out test data across three seeds. See Suppl. Sec.~S1 for dataset versions, training/validation subsets, and partition constraints.

\noindent\textbf{Feature extractors and optimization.}
We use frozen ImageNet-pretrained ResNet-18~\cite{he2016deep}, SqueezeNet~\cite{iandola2016squeezenet}, and MobileNet~\cite{howard2017mobilenets}, with additional ViT-B/16~\cite{dosovitskiy2020image} results in Suppl. Sec.~S4. Model variants, checkpoints, extraction layers, and dimensions appear in Suppl. Sec.~S1. Local classifiers use SGD; the global classifier uses Adam~\cite{kingma2014adam}. Defaults are $B_{\max}=8000$, $\gamma=0.05$, and $\lambda=0.5$, with $B_k$ given by ~\eqref{eq:dynamic_budget}. Primary benchmarks use 250 or 500 server epochs and $\tau\in\{1,2\}$, selected using held-out validation data without test-label access. Optimization and validation details appear in Suppl. Sec.~S5.

\noindent\textbf{Comparators and evaluation.}
Table~\ref{tab:main_results} compares FedLatMix with FedNCM~\cite{legate2023guiding}, Fed3R~\cite{fani2024accelerating}, and FedCOF~\cite{goswami2026covariances} across 54 settings. Table~\ref{tab:expanded_comparison} adds FedPFT~\cite{beitollahi2024parametric}, FedCGS~\cite{guan2025capture}, multi-mean FedCOF and our FedCOF-FullCov adaptation~\cite{goswami2026covariances}, GH-OFL-based Gaussian/Mahalanobis and synthetic-feature distillation heads~\cite{turazza2026gaussian}, FALCON~\cite{liu2026feature} with four token scales and a causal multi-scale autoregressive generator, Fed3R-RF~\cite{fani2024accelerating}, head-only FedAvg~\cite{mcmahan2017communication}, and unmixed controls. Implementation details appear in Suppl. Sec.~S4; cost analyzes appear in Suppl. Sec.~S3. We report top-1 accuracy (mean $\pm$ SD over three runs), total uplink (MiB), and wall-clock runtime on an NVIDIA RTX PRO 6000 GPU. Client time averages across clients and excludes frozen-encoder extraction.

\subsection{Classification Performance}
\label{subsec:main_results}

\noindent\textbf{Multi-dataset benchmark.}
FedLatMix leads three statistical baselines in 48 of 54 dataset--backbone--partition settings (Table~\ref{tab:main_results}). With ResNet-18 at $\alpha=0.01$, it achieves $67.17\%$, $86.01\%$, and $65.70\%$ on CIFAR-100, CIFAR-10, and CUB-200, exceeding the strongest baselines by $10.59$, $8.15$, and $5.71$ points, respectively (FedCOF on CIFAR and FedNCM on CUB-200). On CIFAR-100 with SqueezeNet, it reaches $63.09\%$ versus Fed3R's $43.43\%$, a $19.66$-point gain. However, Fed3R leads on SVHN with ResNet-18 and MobileNet at all three $\alpha$ values; at $\alpha=0.01$, the gaps are $6.42$ points ($67.61\%$ versus $61.19\%$) and $7.92$ points ($70.88\%$ versus $62.96\%$). With frozen ViT-B/16 at $\alpha=0.01$, FedLatMix reaches $79.14\%$ on CIFAR-100 and $73.98\%$ on CUB-200, outperforming evaluated baselines in most transformer settings (Suppl. Sec.~S4).

\begin{figure}[t]
    \centering
    \includegraphics[width=0.95\columnwidth]{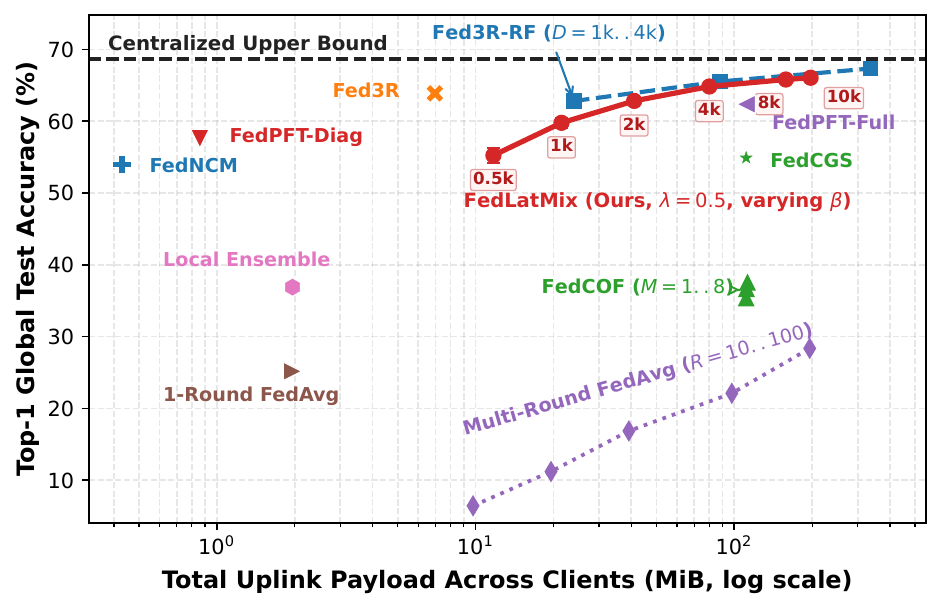}
    \caption{Accuracy--communication trade-off on CIFAR-100/ResNet-18 ($d=512$, 32-bit precision, $K=10$, $\alpha=0.01$), with FedLatMix budgets $B_{\max}\in[500,10000]$. Uplink is summed across clients and, for iterative methods, across rounds.}
    \label{fig:communication_frontier}
\end{figure}
\begin{figure*}[t]
    \centering
    \begin{subfigure}[t]{0.32\textwidth}
        \centering
        \includegraphics[width=\linewidth]{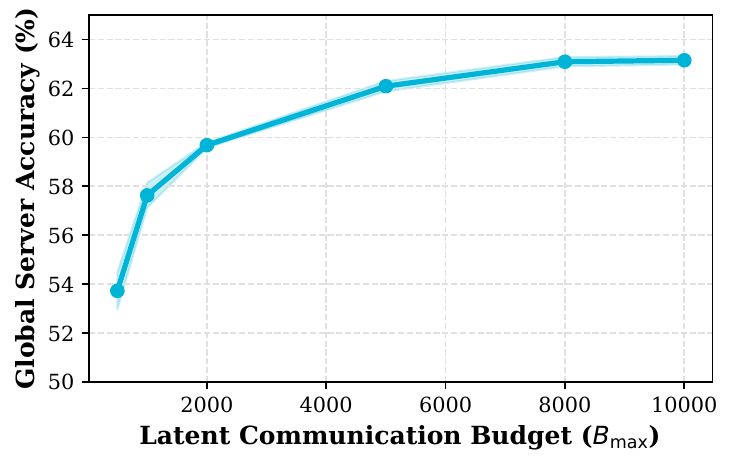}
        \caption{Mixed-latent budget.}
        \label{fig:budget_ablation}
    \end{subfigure}\hfill
    \begin{subfigure}[t]{0.32\textwidth}
        \centering
        \includegraphics[width=\linewidth]{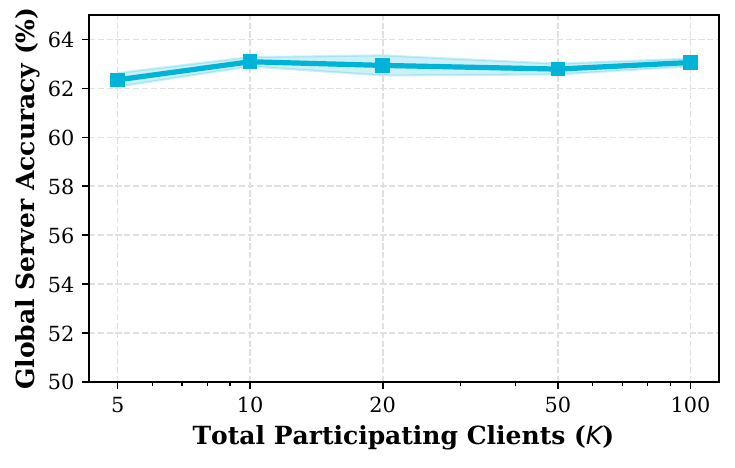}
        \caption{Number of clients.}
        \label{fig:clients_ablation}
    \end{subfigure}\hfill
    \begin{subfigure}[t]{0.32\textwidth}
        \centering
        \includegraphics[width=\linewidth]{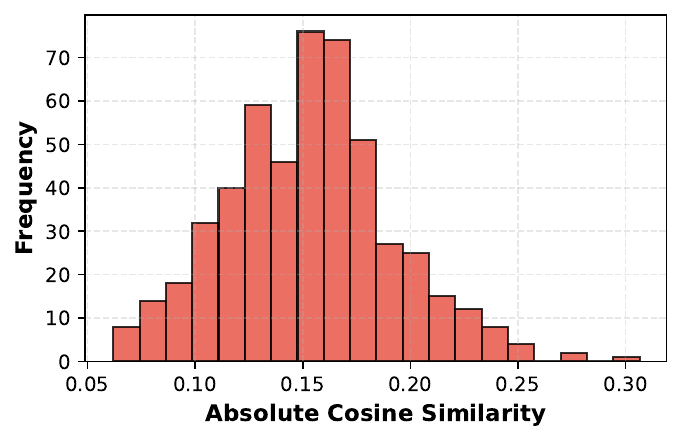}
        \caption{FastICA unmixing evaluation.}
        \label{fig:ica_histogram}
    \end{subfigure}
    \caption{Global accuracy versus (a) mixture budget cap $B_{\max}$ and (b) client count $K$, using SqueezeNet on CIFAR-100 at $\alpha=0.01$. (c) Absolute cosine similarities between FastICA components and original latent vectors in the evaluated unmixing experiment.}
    \label{fig:combined_evaluation}
\end{figure*}

\noindent\textbf{Close competitors and diagnostic controls.}
Table~\ref{tab:expanded_comparison} reports three-seed paired comparisons on CIFAR-100/ResNet-18 ($K=10$, $\alpha=0.01$). With 80 server epochs, fixed and randomized mixing achieve $65.81\%$ and $67.52\%$, respectively, versus $67.17\%$ for fixed midpoints at 250 epochs. Both exceed diagonal/full-covariance FedPFT ($57.58\%$/$62.37\%$), closed-form GH-OFL ($54.61\%$), and autoregressive FALCON ($51.18\%$). Unmixed transfer with local heads reaches $67.55\%$: randomized mixing trails by $0.03$ points, while fixed midpoints sacrifice $1.74$ points but provide $\binom{N_k}{2}$ candidate pairs and lower measured recovery and membership leakage (Table~\ref{tab:privacy_metrics}; Suppl. Sec.~S2). Mean client runtime is $0.44$~s versus FALCON's $3.78$~s, an $8.6\times$ speedup. On SVHN, low teacher accuracy ($15.28\%$) and high ECE ($74.6\%$) suggest teacher quality as a limitation. Unregularized Fed3R reaches $63.17\%$, versus $64.33\%$ for centralized probing (Suppl. Sec. S4); tuned Fed3R reaches $67.61\%$ in Table~\ref{tab:main_results}. Additional comparisons appear in Suppl. Sec.~S4.

\noindent\textbf{Accuracy--communication trade-off.}
Figure~\ref{fig:communication_frontier} reports total uplink. At $B_{\max}=500$, FedLatMix achieves $55.24\%$ at $11.72$~MiB, versus FedNCM's $53.97\%$ at $0.43$~MiB. At $B_{\max}=4000$, it reaches $64.84\%$ at $80.08$~MiB, versus Fed3R's $63.88\%$ at $6.96$~MiB and full-covariance FedPFT's $62.37\%$ at $111.15$~MiB. Head-only FedAvg achieves $47.31\%$ at $195.69$~MiB over 100 rounds with 10 local epochs. Increasing the mixture budget therefore improves accuracy at additional communication cost.

\subsection{Ablation Studies}
\label{subsec:ablations}

\noindent\textbf{Mixture budget and federation size.} On CIFAR-100/SqueezeNet at $\alpha=0.01$, accuracy rises from $57.63\%$ at $B_{\max}=1000$ to approximately $63.15\%$ at $B_{\max}=10000$, with diminishing gains (\Cref{fig:budget_ablation}), and remains near $63\%$ across $K\in[5,100]$ (\Cref{fig:clients_ablation}). With a fixed total mixture budget $B_{\mathrm{tot}}=80{,}000$, increasing $K$ from 5 to 100 reduces accuracy from $66.45\%$ to $64.42\%$ on ResNet-18 and from $61.28\%$ to $59.35\%$ on SqueezeNet, indicating moderate sensitivity to federation size (Suppl. Sec.~S4).

\begin{table}[t]
\centering
\caption{Component ablation on CIFAR-100/ResNet-18 ($K=10$, $\alpha=0.01$, $B_{\max}=8000$). Accuracy is mean $\pm$ SD over three runs with identical teachers and payload sizes ($158.21$~MiB). Here, $w$ denotes the teacher confidence weight in \eqref{eq:confidence_weight} and $\bar{w}$ is its mean across samples. Mean-one weight rescaling controls loss scaling, not gradient norms. SVHN results appear in Suppl. Sec.~S4.}
\label{tab:component_ablation}
\setlength{\tabcolsep}{3pt}
\resizebox{\columnwidth}{!}{%
\begin{tabular}{lccc}
\toprule
Features & Uniform & Confidence & Rescaled \\
         & $w=1$ & $w$ & $\widehat{w}=w/\bar{w}$ \\
\midrule
Unmixed & $67.51\pm0.18$ & $\mathbf{67.55\pm0.25}$ & $\mathbf{67.55\pm0.25}$ \\
Midpoints & $65.67\pm0.29$ & $65.81\pm0.36$ & $65.81\pm0.36$ \\
Renormalized midpoints & $65.75\pm0.23$ & $65.92\pm0.34$ & $65.92\pm0.34$ \\
\bottomrule
\end{tabular}%
}
\end{table}

\noindent\textbf{Mixing, normalization, and confidence weighting.}
Table~\ref{tab:component_ablation} evaluates these components on CIFAR-100 with ResNet-18, $\alpha=0.01$, and $B_{\max}=8000$. Unmixed transfer achieves $67.55\%$, compared with $65.81\%$ for arithmetic midpoints and $65.92\%$ for renormalized midpoints (where unit-sphere renormalization computes $\widetilde{z}_{k,m}/\max(\|\widetilde{z}_{k,m}\|_2, 10^{-12})$ to guard against antipodal pairs, though empirically $\|\widetilde{z}_{k,m}\|_2 \ge 0.82$ across all sampled pairs). Midpoint norm correlates weakly with teacher confidence ($r=0.17$). Within-class pairs have a mean norm of $0.929$ and a confidence of $0.979$, versus $0.905$ and $0.728$ for between-class pairs. Standard and mean-rescaled confidence weighting both achieve $65.81\%$, compared with $65.67\%$ for uniform weighting, yielding a modest $+0.14$-point difference. We define the rescaled weights as $\widehat{w}_{k,m}=w_{k,m}/\bar{w}$, where $\bar{w}=B^{-1}\sum_{k,m}w_{k,m}$; independent runs under $w$ and $\widehat{w}$ produce identical accuracy because server training uses Adam without weight decay, which is scale-invariant to constant positive multipliers up to $\epsilon=10^{-8}$, and we additionally sweep the server learning rate in Suppl. Sec. S4. Finally, the distilled student achieves an ECE of $10.2\%$ compared with $63.5\%$ for the local teachers; this reduction reflects the overall effect of multi-client distillation rather than the effect of isolating confidence weighting from uniform weighting.

\noindent\textbf{Pair selection, sampling, and hyperparameter sensitivity.} On CIFAR-100/ResNet-18 at $\alpha=0.01$ (Suppl. Sec.~S4), within-class sampling achieves $66.57\pm0.08\%$, versus $65.81\pm0.36\%$ for class-agnostic and $65.61\pm0.10\%$ for between-class sampling. Between-class sampling is infeasible for single-class SVHN clients: 10 of 30 client partitions ($33.3\%$) across three seeds with $K=10$ and $\alpha=0.01$. Without-replacement sampling achieves $65.87\pm0.33\%$, close to sampling with replacement, which has $0.05\%$ duplicates and is $3.9\times$ faster ($1.82$ versus $7.08$~ms).

Among tested fixed coefficients, $\lambda=0.5$ achieves $65.81\%$, versus $65.36\%$ at $\lambda=0.10$ and $65.50\%$ at $\lambda=0.25$. Uniform and $\mathrm{Beta}(0.5,0.5)$ sampling reach $67.36\pm0.20\%$ and $67.52\pm0.15\%$, approaching unmixed transfer ($67.55\%$). Source-client targets outperform all-client ensembles ($65.81\%$ versus $48.04\pm0.50\%$), consistent with limited class coverage among non-source teachers. Despite higher accuracy from within-class and Beta mixing, our default uses class-agnostic midpoints to avoid class-specific pairing constraints and balance endpoint contributions. For a fixed pair, $\lambda=0.5$ minimizes worst-case sensitivity to replacing either endpoint: $\Delta_2^{\mathrm{mix}}=2\max(\lambda,1-\lambda)=1$. In contrast, $\mathrm{Beta}(0.5,0.5)$ favors coefficients near zero and one, producing mixtures closer to individual endpoints.

\begin{table}[t]
\centering
\caption{Privacy evaluation on CIFAR-100 ($d=512$, $\alpha=0.01$, $B_k=8000$): mean $\pm$ SD over three paired seeds where available. Membership inference uses local training members and class-matched held-out non-members. Arrows indicate lower measured leakage, not formal privacy.}
\label{tab:privacy_metrics}
\setlength{\tabcolsep}{3pt}
\resizebox{0.95\columnwidth}{!}{%
\begin{tabular}{llcc}
\toprule
Attack & Metric & SqueezeNet & ResNet-18 \\
\midrule
\multirow{3}{*}{Feature inversion}
& LPIPS $\uparrow$ & $0.586\pm0.022$ & $0.653\pm0.027$ \\
& SSIM $\downarrow$ & $0.138\pm0.005$ & $0.130\pm0.006$ \\
& PSNR (dB) $\downarrow$ & $11.60\pm0.19$ & $11.48\pm0.21$ \\
\midrule
FastICA unmixing & Absolute cosine $\downarrow$ & $0.617\pm0.021$ & $0.440\pm0.017$ \\
Oracle-index unmixing & LS cosine $\downarrow$ & $0.264$ & $0.264$ \\
\midrule
\multirow{3}{*}{Membership inference}
& AUROC (\%) $\downarrow$ & $76.64\pm3.21$ & $87.00\pm3.13$ \\
& TPR@1\% FPR (\%) $\downarrow$ & $13.76\pm4.27$ & $22.20\pm10.10$ \\
& TPR@0.1\% FPR (\%) $\downarrow$ & $2.64\pm1.88$ & $5.82\pm5.08$ \\
\bottomrule
\end{tabular}%
}
\end{table}

\subsection{Empirical Privacy Evaluation}
\label{subsec:privacy}
We assess non-private FedLatMix through feature inversion, ICA-based unmixing, and membership inference, then evaluate the privacy--utility trade-offs of optional DP extensions. Attack results apply only to the tested protocols and do not establish general protection.

\noindent\textbf{Threat model.} An honest-but-curious server observes the shared encoder, local classifiers $(W_k,b_k)$, and mixed features $\{\widetilde{z}_{k,m}\}_{m=1}^{B_k}$. Source indices are hidden except in the oracle-index diagnostic. Ambiguity in individual midpoints does not establish non-recoverability from the full payload.

\noindent\textbf{Feature inversion.} Table~\ref{tab:privacy_metrics} reports LPIPS/SSIM/PSNR of $0.586/0.138/11.60$ and $0.653/0.130/11.48$ for SqueezeNet and ResNet-18, respectively (PSNR: dB). These show limited fidelity under the tested optimization-based attack, not resistance to stronger attacks. See Suppl. Sec.~S2 for matched payload comparisons.

\noindent\textbf{Unmixing.} FastICA extracts 512 components from 8,000 mixed features. Pairwise absolute-cosine similarities center near $0.15$ (\Cref{fig:ica_histogram}). For unit-normalized components $\hat{u}_{\ell}\in\mathbb{R}^{d}$, averaging $\max_{1\leq i\leq N_k}|\hat{u}_{\ell}^{\top}z_{k,i}|$ over $\ell=1,\ldots,512$ yields $0.617\pm0.021$ on SqueezeNet and $0.440\pm0.017$ on ResNet-18, versus $0.978$ and $0.971$ for unmixed features. For oracle-index least-squares estimates $\hat{z}_{k,i}^{\mathrm{LS}}$, averaging $|(\hat{z}_{k,i}^{\mathrm{LS}})^\top z_{k,i}|/\|\hat{z}_{k,i}^{\mathrm{LS}}\|_2$ over local features yields $0.264$, versus $1.000$ for unmixed transfer; this metric requires nonzero estimates. These procedure-specific results neither equate ICA components with individual sources nor establish underdetermination from low least-squares similarity.

\noindent\textbf{Membership inference.} The attack uses payload cosine proximity and local-classifier confidence (Table~\ref{tab:privacy_metrics}). With class-matched non-members, AUROC reaches $76.64\pm3.21\%$ on SqueezeNet and $87.00\pm3.13\%$ on ResNet-18, versus $87.65\%$ and $89.18\%$ for unmixed transfer. The unmatched protocol yielded $99.77\%$, highlighting sensitivity to non-member selection. Midpoint mixing reduces true-positive rate (TPR) at $1\%$ false-positive rate (FPR) from $60.16\%$ to $13.76\%$ on SqueezeNet and from $71.19\%$ to $22.20\%$ on ResNet-18; at $0.1\%$ FPR, the respective reductions are $49.96\%$ to $2.64\%$ and $65.88\%$ to $5.82\%$. Thus, mixing reduces measured attack success, but substantial membership leakage remains.

\noindent\textbf{Privacy--utility trade-off.} On CIFAR-100/ResNet-18 ($B_{\max}=2000$, $\delta=10^{-5}$), evaluated settings with $\varepsilon\leq100$ reduce TPR at $1\%$ FPR from $19.95\%$ without perturbation to $0.73$--$1.32\%$ for feature-level input perturbation and $1.35$--$1.57\%$ for record-level joint DP. These approach the $1\%$ random-guessing reference, but low attack success does not imply strong formal protection at large $\varepsilon$, such as $50$--$100$. Input perturbation achieves $23.71\pm1.63\%$, $42.39\pm1.76\%$, and $52.26\pm1.06\%$ accuracy at $\varepsilon=20,50,100$, respectively, with labels held fixed for its guarantee. Joint DP combines DP-SGD teacher training and midpoint release under replace-one fixed-size subsampling accounting, achieving $27.45\pm2.65\%$ at $\varepsilon=10$ and $30.80\pm4.47\%$ at $\varepsilon=50$. Both regimes reduce utility; see Suppl. Sec.~S2 for full accounting and additional comparisons.

%% file: sec/5_conclusion.tex
\section{Conclusion}
\label{sec:conclusion}
FedLatMix combines budgeted latent mixing with confidence-weighted distillation in one round, without learned generators or public proxy data. It achieves the highest mean accuracy in 48 of 54 primary settings against three statistical baselines. Randomized mixing approaches unmixed-transfer accuracy, while fixed midpoints reduce measured leakage at an accuracy cost. Optional DP extensions quantify further privacy--utility trade-offs. Source code will be publicly available.

\noindent\textbf{Limitations.}
\label{subsec:limitations}
FedLatMix relies on frozen-encoder transferability and local-teacher quality; confidence weighting can amplify incorrect predictions. Training midpoints differ in norm from inference features, although renormalization changes accuracy only slightly ($65.81\%$ versus $65.92\%$). Gains are not universal, notably on SVHN. Payloads can exceed compact statistical summaries, and total communication grows with federation size despite per-client caps. The default budget excludes clients with $N_k\leq6$; a minimum-one-mixture fallback accommodates $2\leq N_k\leq6$, but distinct pairing remains impossible for $N_k=1$. Non-private payloads retain membership leakage, while DP variants have different protection scopes and substantial utility costs. Future work will explore improved teacher aggregation, adaptive mixing, and better privacy--utility trade-offs.

%% file: sec/supplementary-final-inline.tex
\clearpage
\appendix
\setcounter{section}{0}
\setcounter{table}{0}
\setcounter{figure}{0}
\setcounter{equation}{0}
\setcounter{algorithm}{0}
\renewcommand{\thetable}{S\arabic{table}}
\renewcommand{\thefigure}{S\arabic{figure}}
\renewcommand{\theequation}{S\arabic{equation}}
\renewcommand{\thealgorithm}{\arabic{algorithm}}
\renewcommand{\thesection}{S\arabic{section}}
\renewcommand{\thesubsection}{S\arabic{section}.\arabic{subsection}}
\renewcommand{\thesubsubsection}{S\arabic{section}.\arabic{subsection}.\arabic{subsubsection}}
\makeatletter
\@ifundefined{theHsection}{}{\renewcommand{\theHsection}{supp.\arabic{section}}}
\@ifundefined{theHtable}{}{\renewcommand{\theHtable}{supp.\arabic{table}}}
\@ifundefined{theHfigure}{}{\renewcommand{\theHfigure}{supp.\arabic{figure}}}
\@ifundefined{theHequation}{}{\renewcommand{\theHequation}{supp.\arabic{equation}}}
\makeatother
\maketitlesupplementary

\section{Experimental Protocol and Reproducibility}
\label{sec:appendix_protocol}

We describe the datasets, frozen encoders, client partitions, and implementation used in the main experiments. Algorithm~\ref{alg:fedlatmix} summarizes the default FedLatMix training pipeline.

\noindent\textbf{Dataset splits and preprocessing.} Table~\ref{tab:dataset_protocol} lists the official splits for CIFAR-10 and CIFAR-100~\cite{krizhevsky2009learning}, CUB-200-2011~\cite{wah2011caltech}, STL-10~\cite{coates2011analysis}, SVHN~\cite{netzer2011reading}, and FashionMNIST (FMNIST)~\cite{xiao2017fashion}. We use all 5,000 labeled STL-10 training images and exclude its unlabeled split. For SVHN, we use the core training split and exclude the extra split. We replicate FMNIST grayscale images across three channels, resize all inputs to $224\times224$, and apply ImageNet channel normalization before feature extraction.

\begin{table}[t]
\centering
\caption{Official dataset sizes. Training counts include the examples temporarily held out for hyperparameter selection.}
\label{tab:dataset_protocol}
\small
\resizebox{0.7\columnwidth}{!}{%
\begin{tabular}{lrrr}
\toprule
Dataset & Classes ($C$) & Train & Test \\
\midrule
CIFAR-10     & 10  & 50,000 & 10,000 \\
CIFAR-100    & 100 & 50,000 & 10,000 \\
CUB-200-2011 & 200 &  5,994 &  5,794 \\
STL-10       & 10  &  5,000 &  8,000 \\
SVHN         & 10  & 73,257 & 26,032 \\
FMNIST       & 10  & 60,000 & 10,000 \\
\bottomrule
\end{tabular}}
\end{table}

\noindent\textbf{Client partitions and validation.} For each class $c$ with $n_c$ shuffled training indices, we draw client proportions $\boldsymbol{\pi}_c\sim\mathrm{Dirichlet}(\alpha\mathbf{1}_K)$ and allocate its training examples across the $K$ clients via cumulative integer truncation: we compute $K-1$ cut points $s_{c,k}=\lfloor n_c \sum_{j=1}^{k}\pi_{c,j}\rfloor$ ($k=1,\ldots,K-1$) with $s_{c,0}=0$ and $s_{c,K}=n_c$, and assign slice $[s_{c,k-1},s_{c,k})$ to client $k$, ensuring every training example is assigned to exactly one client and $\sum_{k=1}^{K}N_k=N_{\mathrm{train}}$. In all main benchmarks and $K=10$ evaluations, we enforce a minimum client size of $10$: after the classwise Dirichlet split, any client $i$ with $N_i<10$ receives the first $10-N_i$ examples deterministically reassigned from the currently largest client ($\arg\max_j N_j$, provided the donor holds strictly more than $10-N_i$ examples), guaranteeing no empty clients and $N_k\geq10$ ($M_k\geq45$, hence $B_k\geq2$ at $\gamma=0.05$). Only in the federation-scaling stress test in Section \ref{sec:additional_ablations} ($K\in\{5,10,20,50,100\}$), we disable this minimum-size constraint ($\mathrm{min\_size}=0$) to intentionally observe natural $B_k=0$ ($N_k\leq6$) clients and evaluate the non-zero fallback rule $\max(1,\lfloor\gamma M_k\rfloor)$. The main benchmark uses $K=10$ and $\alpha\in\{0.01,0.05,0.10\}$. During hyperparameter selection, we hold out $10\%$ of each client's training examples using a per-client, class-stratified split and exclude them from teacher fitting and mixture generation: for each class $c$ present on client $k$ with $n_{k,c}$ local examples, if $n_{k,c}\leq1$ no examples are held out (the example remains in local training), whereas if $n_{k,c}\geq2$ we hold out $n_{k,c}^{\mathrm{val}}=\min(n_{k,c}-1,\,\max(1,\,\mathrm{round}(0.1\,n_{k,c})))$ examples so every represented class retains at least one local training example. After selecting the hyperparameters (Section \ref{sec:appendix_hyperparams}), we refit on the full official training split, so $\sum_{k=1}^{K}N_k=N_{\mathrm{train}}$, where $N_{\mathrm{train}}$ is the training count in Table~\ref{tab:dataset_protocol}. Test labels are used only for evaluation.

\noindent\textbf{Random seeds.} We report three paired runs with run seeds $\{42,43,44\}$. Separate random streams govern partitioning, local classifier initialization and minibatch order, and pair sampling. Within each run, all methods use the same client partition. The reported standard deviations capture the combined variation across runs. 


\noindent\textbf{Frozen encoders.} Table~\ref{tab:encoder_spec} identifies the Torchvision ImageNet-1K checkpoints and extraction layers. For each dataset and encoder, all methods use the same cache of $\ell_2$-normalized features. We assume nonzero encoder outputs. Feature dimension $d$ depends on the encoder and is used when computing communication costs.

\begin{table}[t]
\centering
\caption{Frozen encoders and features extracted before classification. All use the Torchvision \texttt{IMAGENET1K\_V1} checkpoint.}
\label{tab:encoder_spec}
\small
\begin{tabular}{@{}llr@{}}
\toprule
Encoder & Extracted feature & $d$ \\
\midrule
ResNet-18~\cite{he2016deep} & Global average pool & 512 \\
SqueezeNet~1.1~\cite{iandola2016squeezenet} & Pooled final fire block & 512 \\
MobileNet~\mbox{\cite{howard2017mobilenets}} & Global average pool & 1280 \\
ViT-B/16~\cite{dosovitskiy2020image} & Final \texttt{[CLS]} token & 768 \\
\bottomrule
\end{tabular}
\end{table}

\noindent\textbf{FedLatMix implementation.} Local affine classifiers share the same $C$ output coordinates and class ordering. In the default protocol, each client independently samples unordered pairs of distinct indices with replacement across draws. It retains repeated midpoints as separate entries and uploads them without renormalization. At $\gamma=0.05$, clients with $N_k\leq6$ upload their classifier parameters but contribute no distillation examples. During distillation, only the global affine classifier is updated. At inference, it receives unit-normalized features from the frozen encoder and predicts the class with the largest logit.
Algorithm \ref{alg:fedlatmix} presents the entire training pipeline of FedLatMix.

\noindent\textbf{Baseline verification.} With full client participation and a fixed training split, changing $\alpha$ redistributes examples across clients while preserving their global sums. FedNCM recovers each global class mean by aggregating class feature sums and counts. For Fed3R, let $Z_k\in\mathbb{R}^{N_k\times d}$ contain the client features as rows and $Y_k\in\{0,1\}^{N_k\times C}$ contain their one-hot labels. Its ridge solution depends on $\sum_k Z_k^\top Z_k$ and $\sum_k Z_k^\top Y_k$. For fixed features and regularization, both statistics are partition-invariant in exact arithmetic. Across the three $\alpha$ values, the reported Fed3R mean accuracies in Table~1 of the main paper differ by at most $0.01$ percentage points for each dataset and encoder. We corrected a cache-key collision in the initial FedNCM evaluation and recomputed its results separately for each backbone. Table~\ref{tab:fedncm_audit} reports the corrected accuracies. We have used MobileNetV2 variant of MobileNet \cite{howard2017mobilenets} in our experiments.

\begin{table}[t]
\centering
\caption{Corrected FedNCM top-1 test accuracy (\%) by frozen encoder. Each entry applies to all three $\alpha$ values under full client participation.}
\label{tab:fedncm_audit}
\footnotesize
\setlength{\tabcolsep}{3pt}
\begin{tabular}{@{}lrrrr@{}}
\toprule
Dataset & SqueezeNet & ResNet-18 & MobileNetV2 & ViT-B/16 \\
\midrule
CIFAR-10     & 65.40 & 77.70 & 78.44 & 91.19 \\
CIFAR-100    & 41.35 & 53.97 & 55.86 & 70.14 \\
CUB-200-2011 & 44.56 & 59.99 & 64.60 & 60.80 \\
STL-10       & 80.15 & 92.94 & 92.11 & 97.14 \\
SVHN         & 38.64 & 34.58 & 34.81 & 29.70 \\
FMNIST       & 76.99 & 78.69 & 79.86 & 79.14 \\
\bottomrule
\end{tabular}
\end{table}

\algrenewcommand{\algorithmicrequire}{\textbf{Input:}}
\algrenewcommand{\algorithmicensure}{\textbf{Output:}}

\begin{algorithm}[t]
\footnotesize
\algrenewcommand{\algorithmicindent}{0.8em}
\algrenewcommand{\algorithmicrequire}{\textbf{Input:}}
\algrenewcommand{\algorithmicensure}{\textbf{Output:}}
\caption{FedLatMix: One-Shot Latent Mixing and Distillation}
\label{alg:fedlatmix}
\begin{algorithmic}[1]
\Require Local datasets $\{\mathcal{D}_k\}_{k=1}^{K}$; shared frozen encoder $E$; global class count $C$; integer cap $B_{\max}\geq1$; budget factor $\gamma\in(0,1)$; temperature $\tau>0$; local and server optimization settings
\Ensure Global affine classifier $C_{\mathrm{global}}$, provided $B=\sum_k B_k>0$
\Statex \textbf{Assumptions:} Shared preprocessing and class ordering; $E(x_{k,i})\neq0$ for every local input

\Statex \textbf{Client-side processing (independently for each client)}
\For{$k=1,\ldots,K$}
    \State $N_k\gets|\mathcal{D}_k|$
    \For{$i=1,\ldots,N_k$}
        \State $z_{k,i}\gets E(x_{k,i})/\|E(x_{k,i})\|_2$
    \EndFor
    \State Initialize $C_k(z)=W_kz+b_k$ with all $C$ outputs
    \State Train $(W_k,b_k)$ by SGD on local cross-entropy using $\{(z_{k,i},y_{k,i})\}_{i=1}^{N_k}$
    \State $M_k\gets\binom{N_k}{2}$
    \State $B_k\gets\min\{B_{\max},\lfloor\gamma M_k\rfloor\}$
    \State Initialize an empty indexed collection $\widetilde{\mathcal{Z}}_k$
    \For{$m=1,\ldots,B_k$}
        \State Independently sample $(i,j)$ uniformly from $\{(i,j):1\leq i<j\leq N_k\}$
        \State $\widetilde{z}_{k,m}\gets(z_{k,i}+z_{k,j})/2$ \Comment{No renormalization}
        \State Append $\widetilde{z}_{k,m}$ to $\widetilde{\mathcal{Z}}_k$ \Comment{Retain repeated draws}
    \EndFor
    \State Upload $(\widetilde{\mathcal{Z}}_k,W_k,b_k)$ once
\EndFor

\Statex \textbf{Server-side soft-target reconstruction}
\State $B\gets\sum_{k=1}^{K}B_k$
\If{$B=0$}
    \State \Return \textbf{failure}: no distillation examples
\EndIf
\State Initialize an empty indexed collection $\widetilde{\mathcal{D}}_{\mathrm{global}}$
\For{$k=1,\ldots,K$}
    \For{$m=1,\ldots,B_k$}
        \State $\widetilde{p}_{k,m}\gets\sigma\!\left(C_k(\widetilde{z}_{k,m})/\tau\right)$
        \State $w_{k,m}\gets\max_{c\in\{1,\ldots,C\}}[\widetilde{p}_{k,m}]_c$
        \State Append $(\widetilde{z}_{k,m},\widetilde{p}_{k,m})$ to $\widetilde{\mathcal{D}}_{\mathrm{global}}$ and store its weight $w_{k,m}$
    \EndFor
\EndFor
\State Keep all local classifiers, targets, and weights fixed

\Statex \textbf{Confidence-weighted global distillation}
\State Initialize $C_{\mathrm{global}}(z)=W_{\mathrm{global}}z+b_{\mathrm{global}}$ with $C$ outputs
\For{each server training epoch}
    \State Shuffle the entry indices of $\widetilde{\mathcal{D}}_{\mathrm{global}}$
    \For{each minibatch of indices $\mathcal{B}$}
        \For{each $(k,m)\in\mathcal{B}$}
            \State $q_{k,m}\gets\sigma\!\left(C_{\mathrm{global}}(\widetilde{z}_{k,m})/\tau\right)$
        \EndFor
        \State Compute the entry-averaged minibatch loss:
        \Statex $\displaystyle
        \qquad \mathcal{L}_{\mathcal{B}}
        =\frac{\tau^2}{|\mathcal{B}|}
        \sum_{(k,m)\in\mathcal{B}}
        w_{k,m}D_{\mathrm{KL}}\!\left(
        \widetilde{p}_{k,m}\,\middle\|\,q_{k,m}
        \right)$
        \State Update only $(W_{\mathrm{global}},b_{\mathrm{global}})$ using Adam and $\nabla\mathcal{L}_{\mathcal{B}}$
    \EndFor
\EndFor
\State \Return $C_{\mathrm{global}}$
\end{algorithmic}
\end{algorithm}

\section{Privacy Evaluation: Protocol and Limitations}
\label{sec:appendix_reconstruction}
\noindent\textbf{Threat model.} An honest-but-curious server observes each client's mixed features, classifier parameters $(W_k,b_k)$, the shared encoder $E$, preprocessing, and the midpoint coefficient $\lambda=0.5$. Only the oracle diagnostic receives the source indices $(i,j)$ for each mixture.

\begin{figure*}[t]
    \centering
    \includegraphics[width=0.92\textwidth]{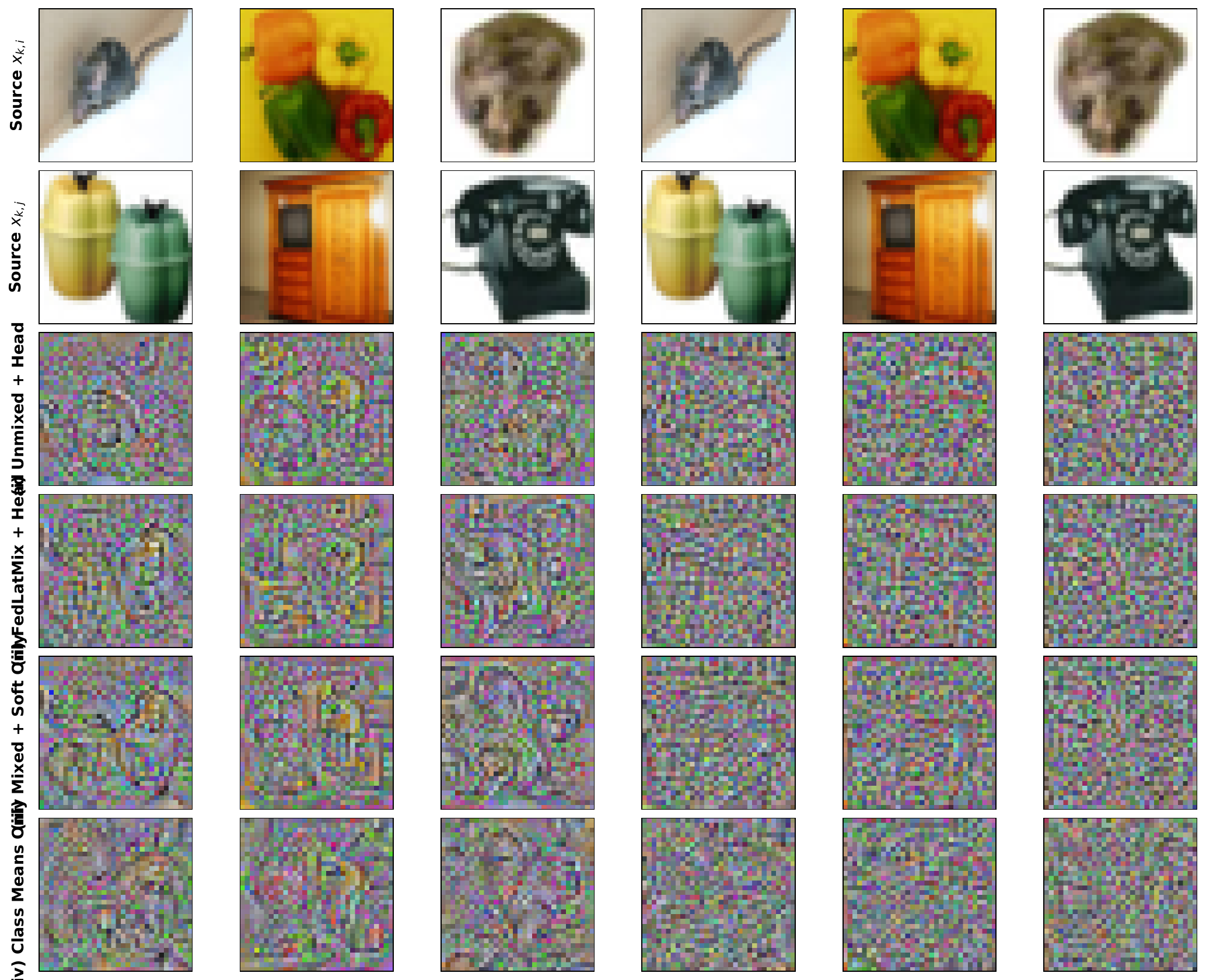}
    \caption{\textbf{Qualitative Feature Inversion Comparison on CIFAR-100 ($B_k=8000, \alpha=0.01$).} \textit{Top two rows:} Ground-truth private client images corresponding to source embeddings $z_{k,i}$ and $z_{k,j}$ across SqueezeNet (Pairs 1--3) and ResNet-18 (Pairs 4--6). \textit{Bottom four rows:} Optimization-based feature inversion reconstructions from (i) direct unmixed features + local head, (ii) FedLatMix midpoints + local head, (iii) midpoints + soft targets only, and (iv) class means only. These visual examples characterize the evaluated inversion procedure and do not imply resistance to membership inference or formal privacy guarantees.}
    \label{fig:reconstruction_grid}
\end{figure*}
\begin{table*}[t]
\centering
\caption{\textbf{Matched privacy attack comparison} on CIFAR-100 (SqueezeNet and ResNet-18, $d=512$, $\alpha=0.01$, $B_k=8000$, 3 paired seeds) across four client payload representations under identical attacker compute budgets.}
\label{tab:attack_comparison}
\small
\resizebox{\textwidth}{!}{%
\begin{tabular}{llcccccccc}
\toprule
Backbone & Released client payload & LPIPS $\uparrow$ & SSIM $\downarrow$ & PSNR (dB) $\downarrow$ & Membership AUROC (\%) $\downarrow$ & TPR@1\% FPR (\%) $\downarrow$ & TPR@0.1\% FPR (\%) $\downarrow$ & FastICA Cos $\downarrow$ & Oracle-LS Cos $\downarrow$ \\
\midrule
\multirow{4}{*}{\textbf{SqueezeNet}}
& (i) Direct unmixed features + local head & $0.626\pm0.022$ & $0.126\pm0.005$ & $10.90\pm0.28$ & $87.65\pm3.66$ & $60.16\pm8.12$ & $49.96\pm10.02$ & $0.978\pm0.008$ & $1.000$ \\
& \textbf{(ii) Mixed features + local head (FedLatMix)} & $0.586\pm0.022$ & $0.138\pm0.005$ & $11.60\pm0.19$ & $76.64\pm3.21$ & $13.76\pm4.27$ & $2.64\pm1.88$ & $0.617\pm0.021$ & $0.264$ \\
& (iii) Mixed features + soft targets only & $0.565\pm0.019$ & $0.143\pm0.005$ & $11.65\pm0.20$ & $82.14\pm3.24$ & $20.44\pm8.62$ & $4.63\pm4.52$ & $0.617\pm0.021$ & $0.264$ \\
& (iv) Class means only (FedNCM) & $0.565\pm0.026$ & $0.150\pm0.009$ & $11.67\pm0.18$ & $51.27\pm0.80$ & $1.07\pm0.18$ & $0.22\pm0.18$ & $0.872\pm0.008$ & $0.872$ \\
\midrule
\multirow{4}{*}{\textbf{ResNet-18}}
& (i) Direct unmixed features + local head & $0.690\pm0.030$ & $0.118\pm0.009$ & $10.82\pm0.30$ & $89.18\pm3.23$ & $71.19\pm7.97$ & $65.88\pm8.00$ & $0.971\pm0.010$ & $1.000$ \\
& \textbf{(ii) Mixed features + local head (FedLatMix)} & $0.653\pm0.027$ & $0.130\pm0.006$ & $11.48\pm0.21$ & $87.00\pm3.13$ & $22.20\pm10.10$ & $5.82\pm5.08$ & $0.440\pm0.017$ & $0.264$ \\
& (iii) Mixed features + soft targets only & $0.651\pm0.028$ & $0.130\pm0.006$ & $11.51\pm0.20$ & $91.78\pm3.55$ & $31.82\pm18.55$ & $6.83\pm5.83$ & $0.440\pm0.017$ & $0.264$ \\
& (iv) Class means only (FedNCM) & $0.640\pm0.034$ & $0.135\pm0.006$ & $11.62\pm0.24$ & $51.89\pm0.67$ & $1.25\pm0.02$ & $0.05\pm0.04$ & $0.859\pm0.004$ & $0.859$ \\
\bottomrule
\end{tabular}}
\end{table*}
\begin{table*}[!htbp]
\centering
\caption{\textbf{Plug-and-play differential privacy benchmark on CIFAR-100} (ResNet-18, $d=512$, $K=10$, $\alpha=0.01$, $B_{\max}=2000$, $\delta=10^{-5}$, 3 paired seeds). Classical Gaussian columns use nominal settings $\varepsilon_{\mathrm{nom}}$ with noise multiplier $\sigma_{\mathrm{mult}}=\sigma_{\mathrm{coord}}/\Delta_2$; the Analytic $\varepsilon_{\mathrm{exact}}$ column reports their exact certified $(\varepsilon_{\mathrm{exact}},\delta)$-DP budget via Theorem~8 of Balle \& Wang~\cite{supp:balle2018}. The two composed RDP columns (WBK19 and Record-Level Joint DP) directly calibrate noise to the exact target $\varepsilon$ in column~1 via~\cite{wang2019subsampled,supp:balle2020}. Values report Top-1 test accuracy ($\text{mean}\pm\text{SD}$ \%), with empirical membership inference leakage ($\mathrm{TPR}@1\%\mathrm{FPR}$ \%) in parentheses.}
\label{tab:dp_summary}
\small
\resizebox{\textwidth}{!}{%
\begin{tabular}{ccccccccc}
\toprule
Setting $\varepsilon$ & $\sigma_{\mathrm{mult}}$ & Analytic $\varepsilon_{\mathrm{exact}}$ & Midpoint noise & Midpoint noise & Replace-One Sub.\ RDP & Feature input noise & DP-Unmixed input noise & Record-Level Joint DP \\
($\delta=10^{-5}$) & ($\sigma_{\mathrm{coord}}/\Delta_2$) & (Balle \& Wang~\cite{supp:balle2018}) & ($r_{\mathrm{pub}}=1/\sqrt{2}$ Acc \%) & (No Renorm Acc \%) & (WBK19~\cite{wang2019subsampled} Acc \%) & FedLatMix ($\Delta_2=2$) Acc / TPR@1\% & ($\Delta_2=2$) Acc / TPR@1\% & (DP-SGD + $B_k$ Mid Acc / TPR@1\%) \\
\midrule
$0.5$ & $9.6896$ & $0.35$ & $1.69\pm0.28$ & $1.00\pm0.00$ & $6.12\pm2.59$ & $1.27\pm0.26$ ($0.75\%$) & $1.22\pm0.16$ ($0.76\%$) & $1.01\pm0.13$ ($1.55\%$) \\
$1.0$ & $4.8448$ & $0.75$ & $1.99\pm0.41$ & $1.04\pm0.07$ & $8.19\pm3.30$ & $1.46\pm0.26$ ($0.73\%$) & $1.53\pm0.21$ ($0.76\%$) & $1.18\pm0.21$ ($1.57\%$) \\
$5.0$ & $0.9690$ & $4.54$ & $6.10\pm2.14$ & $1.40\pm0.46$ & $15.74\pm2.51$ & $4.89\pm0.35$ ($0.78\%$) & $5.02\pm0.37$ ($0.69\%$) & $11.97\pm1.76$ ($1.54\%$) \\
$10.0$ & $0.4845$ & $10.39$ & $15.04\pm2.54$ & $4.65\pm2.56$ & $19.81\pm3.20$ & $11.32\pm0.80$ ($0.78\%$) & $12.34\pm1.19$ ($0.74\%$) & $27.45\pm2.65$ ($1.36\%$) \\
$15.0$ & $0.3230$ & $17.37$ & $23.84\pm1.20$ & $9.15\pm3.80$ & $24.38\pm1.41$ & $17.97\pm1.33$ ($0.80\%$) & $19.34\pm2.01$ ($0.77\%$) & $28.26\pm3.91$ ($1.45\%$) \\
$20.0$ & $0.2422$ & $25.44$ & $30.58\pm1.66$ & $16.83\pm5.42$ & $25.57\pm1.46$ & $23.71\pm1.63$ ($0.78\%$) & $25.34\pm1.89$ ($0.85\%$) & $28.04\pm4.57$ ($1.40\%$) \\
$50.0$ & $0.0969$ & $96.43$ & $46.95\pm1.99$ & $46.59\pm2.51$ & $27.70\pm1.43$ & $42.39\pm1.76$ ($1.29\%$) & $44.65\pm0.97$ ($1.04\%$) & $30.80\pm4.47$ ($1.35\%$) \\
$100.0$ & $0.0484$ & $300.14$ & $55.08\pm1.13$ & $55.90\pm1.10$ & $28.82\pm1.47$ & $52.26\pm1.06$ ($1.32\%$) & $53.72\pm0.78$ ($2.92\%$) & $31.58\pm4.47$ ($1.35\%$) \\
$200.0$ & $0.0242$ & $1027.18$ & $59.38\pm0.64$ & $60.17\pm0.54$ & $29.60\pm1.44$ & $57.76\pm0.72$ ($5.39\%$) & $59.73\pm0.58$ ($22.54\%$) & $32.22\pm4.44$ ($1.30\%$) \\
$\infty$ & $0.0000$ & $\infty$ & $62.83\pm0.49$ & $62.83\pm0.49$ & $62.83\pm0.49$ & $62.83\pm0.49$ ($19.95\%$) & $64.88\pm0.41$ ($33.20\%$) & $62.83\pm0.49$ ($19.95\%$) \\
\bottomrule
\end{tabular}}
\end{table*}

\noindent\textbf{Optimization-based feature inversion.} 
To evaluate visual reconstruction on CIFAR-100 (SqueezeNet and ResNet-18, $d=512$, $\alpha=0.01$, $B_k=8000$), the attacker optimizes a synthetic input image $\hat{x}\in[0,1]^{3\times 224\times 224}$ initialized from Gaussian noise to minimize the cosine distance between $E(\hat{x})/\|E(\hat{x})\|_2$ and a target payload vector $\widetilde{z}_{k,m}$, regularized with Total Variation (TV) and $\ell_2$ image priors using Adam. For each attacked mixture $\widetilde{z}_{k,m}=0.5z_{k,i}+0.5z_{k,j}$, we compare the reconstructed image $\hat{x}$ against both underlying ground-truth source images $(x_{k,i},x_{k,j})$ and record the best-matching (closest) source similarity under PSNR, SSIM, and LPIPS. Figure~\ref{fig:reconstruction_grid} visualizes representative inversion results across payload types, and Table~\ref{tab:attack_comparison} reports matched payload comparisons of reconstruction fidelity and attack leakage across all four client payload representations under identical attacker compute budgets.

\noindent\textbf{Unmixing.} \noindent\textbf{Unmixing.} We apply whitened FastICA to 8,000 mixed features and compare each of the 512 recovered component directions with all local source features (Table~\ref{tab:attack_comparison}). Pairwise absolute cosine similarities center near $0.15$. Averaging the largest absolute cosine for each component gives $0.617\pm0.021$ for SqueezeNet and $0.440\pm0.017$ for ResNet-18, compared with $0.978\pm0.008$ and $0.971\pm0.010$ for unmixed features. Components need not correspond to individual records. Given the source indices, the oracle observes the system
\begin{equation}
\widetilde Z=AZ,
\label{eq:joint_unmixing}
\end{equation}
where $Z\in\mathbb{R}^{N_k\times d}$ contains source features and each row of $A\in\mathbb{R}^{B_k\times N_k}$ has two entries equal to $1/2$. In our empirical oracle-index least-squares evaluation ($\widehat{Z} = A^\dagger \widetilde{Z}$, computed via the minimum-norm pseudoinverse), minimum-norm pseudoinverse recovery achieves a cosine similarity of $0.264$ against the true source embeddings (versus $1.000$ for unmixed features), though whenever $A$ has full column rank, noiseless source features remain algebraically determined. Thus, the ambiguity of a single midpoint does not imply information-theoretic non-recoverability from the full payload.

\noindent\textbf{Membership inference.} On CIFAR-100 ($\alpha=0.01$), we evaluate a class-balanced pool of client $k$'s training examples (members) and class-matched held-out test examples (non-members). Membership refers to inclusion in $\mathcal{D}_k$, regardless of whether the example was sampled as a mixture endpoint. For a query image $x$, let $z=E(x)/\|E(x)\|_2$. In our implementation, both the query embedding and every transmitted payload vector are explicitly $\ell_2$-normalized prior to computing the maximum cosine similarity, and local-classifier confidence is evaluated at unit temperature ($\tau=1$):
\begin{equation}
\begin{aligned}
s_{\mathrm{cos}}(x;k)
&= \max_{m:\,\|\widetilde{z}_{k,m}\|_2>0}
\frac{z^\top\widetilde{z}_{k,m}}{\|\widetilde{z}_{k,m}\|_2}, \\
s_{\mathrm{conf}}(x;k)
&= \max_{1\leq c\leq C}[\sigma(C_k(z))]_c.
\end{aligned}
\end{equation}
The combined membership score is formed as
\begin{equation}
\begin{aligned}
&S(x;k) = \\
&\begin{cases}
s_{\mathrm{cos}}(x;k) + 0.20\,s_{\mathrm{conf}}(x;k), & \text{if } (W_k,b_k)\text{ is sent (i, ii)}, \\
s_{\mathrm{cos}}(x;k), & \text{otherwise (iii, iv)}.
\end{cases}
\end{aligned}
\end{equation}

Table~\ref{tab:attack_comparison} reports means over three paired seeds. Relative to unmixed transfer, midpoint mixing reduces AUROC from $87.65\%$ to $76.64\%$ on SqueezeNet and from $89.18\%$ to $87.00\%$ on ResNet-18. At $1\%$ FPR, TPR falls from $60.16\%$ to $13.76\%$ and from $71.19\%$ to $22.20\%$, respectively. At $0.1\%$ FPR, the corresponding reductions are from $49.96\%$ to $2.64\%$ and from $65.88\%$ to $5.82\%$.

\noindent\textbf{Scope of Privacy Claims.} The server can reconstruct soft targets from the transmitted head and evaluate it on additional inputs. Across both backbones, midpoint inversion has lower LPIPS and higher SSIM and PSNR than unmixed inversion. These best-source measurements do not support reducing visual reconstruction fidelity. Best-match FastICA alignment and membership TPR decrease under the evaluated attacks.
\begin{figure*}[!htbp]
    \centering
    \includegraphics[width=0.95\textwidth]{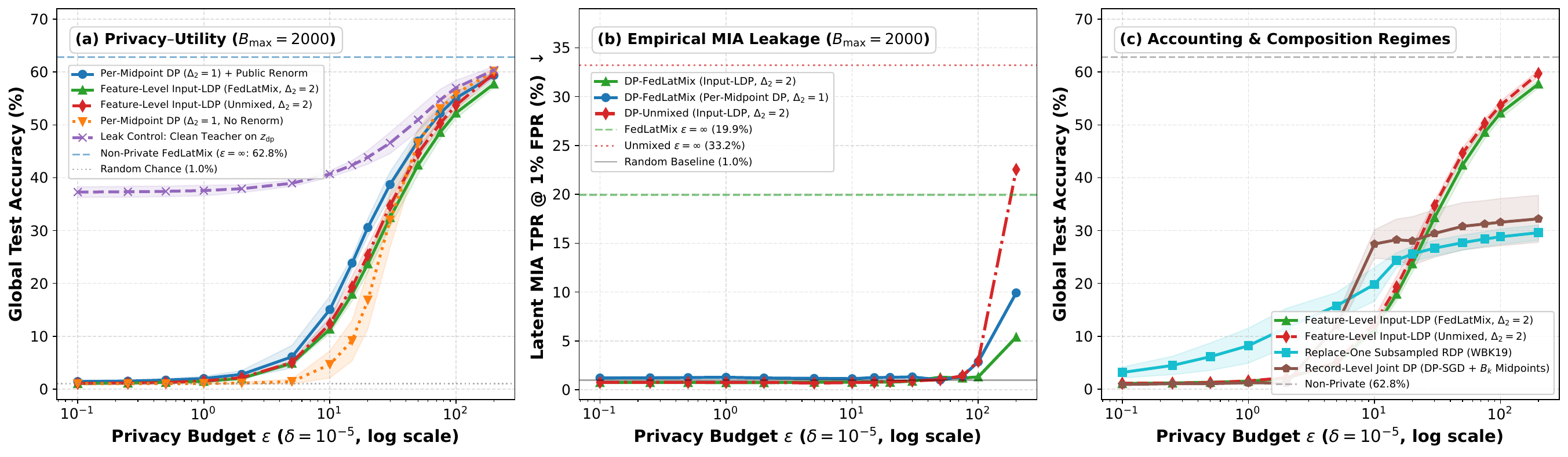}
    \caption{Accuracy and membership inference on CIFAR-100 with ResNet-18 ($B_{\max}=2000$, $\delta=10^{-5}$, three paired seeds). The horizontal coordinate denotes the nominal setting for classical Gaussian schedules (exact analytic $\varepsilon_{\mathrm{exact}}$ values appear in Table~\ref{tab:dp_summary}) and the exact target budget for composed RDP mechanisms.}
    \label{fig:dp_tradeoff_curve}
\end{figure*}

\begin{figure*}[!htbp]
    \centering
    \includegraphics[width=0.8\textwidth]{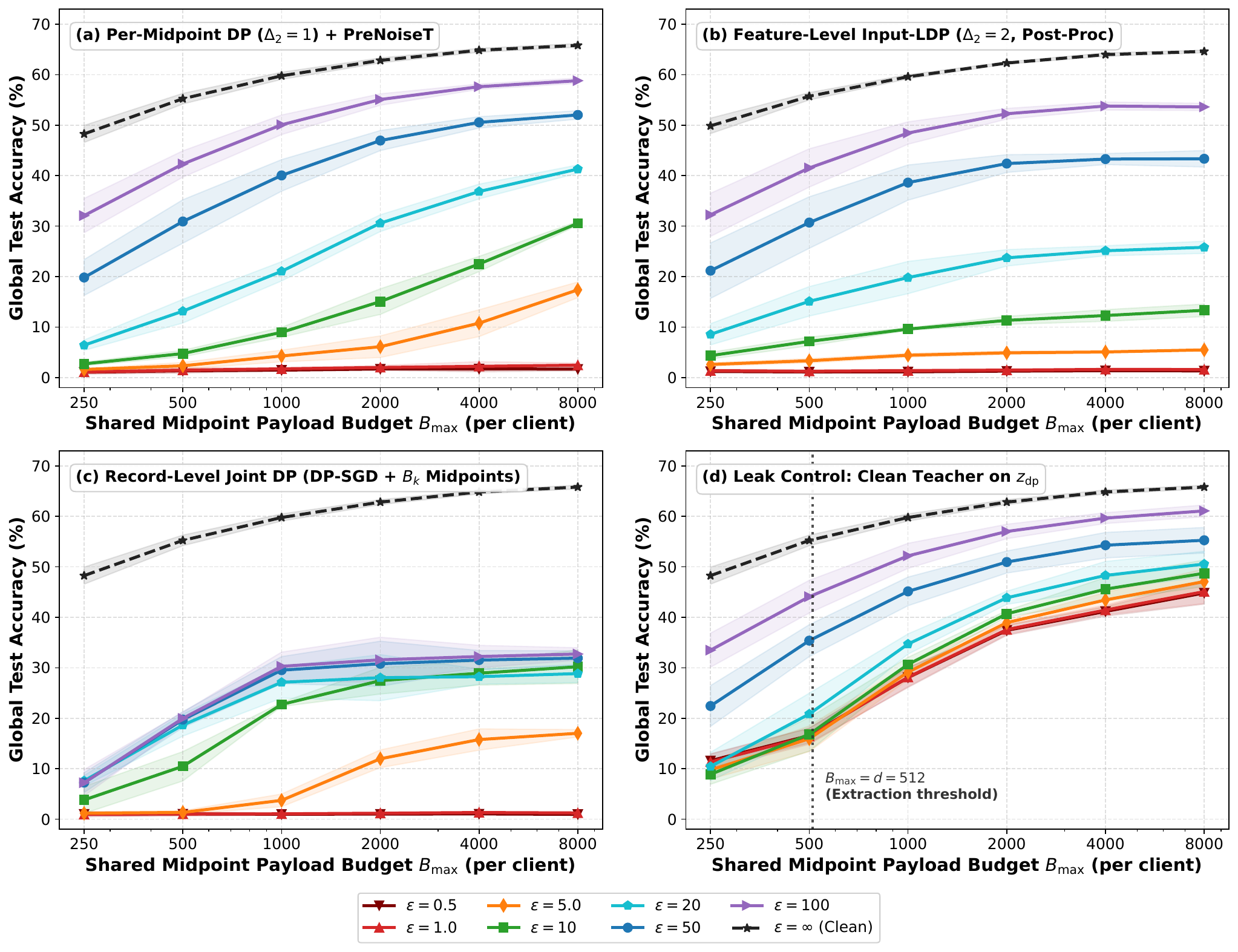}
    \caption{Effect of the mixture cap ($B_{\max}=250$--$8000$) and perturbation setting on CIFAR-100 with ResNet-18 ($\delta=10^{-5}$, three paired seeds). The clean-teacher configuration is a diagnostic.}
    \label{fig:dp_budget_interaction}
\end{figure*}

\subsection{Plug-and-Play Differential Privacy Extension}
\label{sec:appendix_dp}

\noindent\textbf{Adjacency, sensitivity, and accounting regimes.}
We analyze client-side privacy under \emph{replace-one adjacency}: two local datasets $\mathcal{D}_k,\mathcal{D}'_k$ of fixed size $N_k$ are adjacent ($\mathcal{D}_k \sim_R \mathcal{D}'_k$) if they differ in a single image--label pair $(x_{k,i^*},y_{k,i^*}) \mapsto (x'_{k,i^*},y'_{k,i^*})$. The shared encoder $E$ is pretrained on public data (ImageNet-1K) and fixed independently of private data, with unit-normalized outputs $z_{k,i}\in\mathbb{S}^{d-1}$ ($\|z_{k,i}\|_2=1$). Under replace-one adjacency on $\mathbb{S}^{d-1}$, replacing one record changes an unmixed feature by at most $\Delta_2^{\mathrm{unmix}}=\sup_{z,z'\in\mathbb{S}^{d-1}}\|z-z'\|_2=2.0$, whereas for a fixed pair containing the replaced record, the arithmetic midpoint $\widetilde{z}_{k,m}=\frac{1}{2}(z_{k,i}+z_{k,j})$ has sensitivity $\Delta_2^{\mathrm{mid}} = \sup_{z, z' \in \mathbb{S}^{d-1}} \|(z - z')/2\|_2 = 1.0$ (Eq.~(13) in the main text). For any mechanism that samples a fixed-size subset of $m$ distinct records uniformly without replacement from $N_k$ records (marginal inclusion probability $\rho_k=m/N_k$) and applies Gaussian perturbation with noise multiplier $\sigma_{\mathrm{mult}}=\sigma_{\mathrm{coord}}/\Delta_2$, we bound the per-draw R\'enyi divergence at integer order $\nu\in\{2,\dots,1024\}$ under replace-one adjacency using Theorem~9 of Wang et al.~\cite{wang2019subsampled}, capped from above by the conservative non-subsampled Gaussian RDP bound $\nu/(2\sigma_{\mathrm{mult}}^2)$:
Let $a=(2\sigma_{\mathrm{mult}}^2)^{-1}$ and $h(a)=\min\{4(e^{2a}-1),\,2e^{2a}\}$. Then
\begin{equation}
\begin{aligned}
r_\nu^{\mathrm{WBK}}(\rho_k,\sigma_{\mathrm{mult}})
&= \min\!\left\{\nu a,\frac{\ln A_\nu}{\nu-1}\right\}, \\
A_\nu
&= 1+\binom{\nu}{2}\rho_k^2 h(a) \\
&\quad + 2\sum_{j=3}^{\nu}\binom{\nu}{j}\rho_k^j
         e^{a j(j-1)}.
\end{aligned}
\label{eq:wbk_rdp}
\end{equation}
We evaluate four perturbation protocols on CIFAR-100 with ResNet-18 ($d=512$, $K=10$, $\alpha=0.01$, $\delta=10^{-5}$) using paired seeds 42, 43, and 44. The first two protocols isolate feature release. The third treats labels as fixed, and the fourth accounts for the complete image--label record.
\begin{enumerate}
    \item \textbf{Per-midpoint perturbation.} Perturbs each midpoint with $\eta_{k,m}\sim\mathcal{N}(0,\sigma_{\mathrm{coord}}^2 I_d)$ calibrated to single-midpoint sensitivity $\Delta_2^{\mathrm{mid}}=1.0$ ($\sigma_{\mathrm{coord}}=\sqrt{2\ln(1.25/\delta)}/\varepsilon_{\mathrm{nom}}$), followed by data-independent radial projection onto the sphere of fixed public radius $r_{\mathrm{pub}}=1/\sqrt{2}\approx 0.7071$ (the exact analytical norm $\|(z_1+z_2)/2\|_2$ of orthogonal unit vectors on $\mathbb{S}^{d-1}$): $\widehat{z}_{k,m}=\frac{1}{\sqrt{2}}(\widetilde{z}_{k,m}+\eta_{k,m})/\|\widetilde{z}_{k,m}+\eta_{k,m}\|_2$, paired with pre-noise teacher targets (\texttt{PreNoiseT}) as a utility diagnostic. The nominal noise schedule does not certify the clean targets or the complete payload.
    \item \textbf{Replace-One Subsampled Midpoint RDP (WBK19~\cite{wang2019subsampled}):} Accounts for repeated record participation across all $B_k$ midpoint draws ($m_{\mathrm{mid}}=2$ distinct records drawn without replacement per mixture, $\rho_{\mathrm{mid},k}=2/N_k$, $\Delta_2^{\mathrm{mid}}=1.0$), calibrating $\sigma_{\mathrm{coord}}$ so that $B_k\,r_\nu^{\mathrm{WBK}}(\rho_{\mathrm{mid},k},\sigma_{\mathrm{coord}})$ in \eqref{eq:wbk_rdp} converts to $(\varepsilon,\delta)$-DP via Theorem~21 of Balle et~al.~\cite{supp:balle2020}.
    \item \textbf{Feature-level input perturbation ($\Delta_2^{\mathrm{unmix}}=2.0$):} Perturbs and unit-normalizes each local embedding once prior to local training as $z_{k,i}^{\mathrm{dp}}=\mathrm{proj}_{\mathbb{S}^{d-1}}(z_{k,i}+\eta_i)$ with $\eta_i\sim\mathcal{N}(0,\sigma_{\mathrm{in}}^2 I_d)$ scaled using unmixed sensitivity $\Delta_2^{\mathrm{unmix}}=2.0$ ($\sigma_{\mathrm{in}}=2\sqrt{2\ln(1.25/\delta)}/\varepsilon_{\mathrm{nom}}$), and subsequently fits the local classifier $C_k^{\mathrm{dp}}$ and forms all $B_k$ midpoints $\frac{1}{2}(z_{k,i}^{\mathrm{dp}}+z_{k,j}^{\mathrm{dp}})$ exclusively from $\{z_{k,i}^{\mathrm{dp}}\}_{i=1}^{N_k}$. By post-processing, any $B_k$ incurs zero additional feature-privacy cost when labels $\{y_{k,i}\}$ and $N_k$ are held fixed; this regime does not privatize labels. For both classical Gaussian noise schedules above, $\varepsilon_{\mathrm{nom}}$ denotes a nominal setting. For $\varepsilon_{\mathrm{nom}}>1$, the classical formula alone does not establish the stated budget. We therefore compute the exact certified $(\varepsilon_{\mathrm{exact}},\delta=10^{-5})$ guarantee for each noise multiplier $\sigma_{\mathrm{mult}}=\sigma_{\mathrm{coord}}/\Delta_2$ via Theorem~8 of the Analytic Gaussian Mechanism, 
    solving $\Phi\!\left(\frac{1}{2\sigma_{\mathrm{mult}}}-\varepsilon_{\mathrm{exact}}\sigma_{\mathrm{mult}}\right)-e^{\varepsilon_{\mathrm{exact}}}\Phi\!\left(-\frac{1}{2\sigma_{\mathrm{mult}}}-\varepsilon_{\mathrm{exact}}\sigma_{\mathrm{mult}}\right)=\delta$, and report $\varepsilon_{\mathrm{exact}}$ alongside $\varepsilon_{\mathrm{nom}}$ in Table~\ref{tab:dp_summary} (e.g., $\varepsilon_{\mathrm{nom}}=20,50,100$ correspond to exact feature-level budgets $\varepsilon_{\mathrm{exact}}=25.44,96.43,300.14$).
    \item \textbf{Record-Level Joint DP (Composed DP-SGD Teacher + $B_k$ Midpoints):} Protects both features and labels under replace-one adjacency by jointly composing: (a) local linear teacher training via fixed-batch without-replacement DP-SGD ($E_{\mathrm{local}}=20$ epochs, $T_{\mathrm{sgd}}=20\lceil N_k/m_{\mathrm{sgd}}\rceil$ steps, batch size $m_{\mathrm{sgd}}=\min(256,N_k)$ drawn uniformly without replacement at rate $\rho_{\mathrm{sgd},k}=m_{\mathrm{sgd}}/N_k$, SGD learning rate $\eta_{\mathrm{sgd}}=2.0$, per-example gradient clipping threshold $C_{\mathrm{grad}}=1.0$, replace-one gradient-sum sensitivity $\Delta_2^{\mathrm{grad}}=2C_{\mathrm{grad}}=2.0$, and noise multiplier $\sigma_{\mathrm{mult,sgd}}=\sigma_{\mathrm{sgd}}/(2C_{\mathrm{grad}})$); and (b) Gaussian perturbation of all $B_k$ midpoints ($\Delta_2^{\mathrm{mid}}=1.0$, $\rho_{\mathrm{mid},k}=2/N_k$, $\sigma_{\mathrm{mult,mid}}=\sigma_{\mathrm{mid}}$) projected onto the fixed public radius $r_{\mathrm{pub}}=1/\sqrt{2}$. Both mechanisms are composed directly in R\'enyi DP as $R_{\mathrm{joint}}(\nu)=T_{\mathrm{sgd}}\,r_\nu^{\mathrm{WBK}}(\rho_{\mathrm{sgd},k},\sigma_{\mathrm{mult,sgd}})+B_k\,r_\nu^{\mathrm{WBK}}(\rho_{\mathrm{mid},k},\sigma_{\mathrm{mult,mid}})$ (initialized from an equal $50\%/50\%$ budget split and scaled jointly) and converted once to $(\varepsilon,\delta)$-DP~\cite{supp:balle2020}. Server-side evaluation $C_k^{\mathrm{dp}}(\widehat{z}_{k,m})$ and distillation are then pure post-processing.
\end{enumerate}

\noindent\textbf{Key empirical findings.} Figures~\ref{fig:dp_tradeoff_curve} and~\ref{fig:dp_budget_interaction} and Table~\ref{tab:dp_summary} summarize the results:
\textbf{Teacher access.} With an unprivatized teacher evaluated on noisy features, accuracy ranges from $11.35\%$ to $11.59\%$ at $B_{\max}=250$ and from $37.28\%$ to $45.09\%$ at $B_{\max}\geq2000$ for the reported low-noise-budget settings ($\varepsilon_{\mathrm{nom}}\leq1$, exact $\varepsilon_{\mathrm{exact}}\leq0.75$). Accuracy alone does not establish teacher recovery. A clean teacher or clean targets require their own privacy analysis whenever released.
\textbf{Public-radius projection.} At nominal settings $\varepsilon_{\mathrm{nom}}=15$ and $20$ (exact $\varepsilon_{\mathrm{exact}}=17.37$ and $25.44$), projection increases accuracy by $14.69$ and $13.75$ percentage points, respectively. Comparisons with input perturbation also change the stage at which noise is applied, so they do not isolate sensitivity alone.
\textbf{Membership and utility.} At nominal input settings $\varepsilon_{\mathrm{nom}}=100$ and $200$ (exact $\varepsilon_{\mathrm{exact}}=300.14$ and $1027.18$), mixing reduces TPR at $1\%$ FPR from $2.92\%$ to $1.32\%$ and from $22.54\%$ to $5.39\%$, respectively. Joint privatization achieves $27.45\pm2.65\%$, $28.04\pm4.57\%$, and $30.80\pm4.47\%$ accuracy at accounted budgets $\varepsilon=10,20,50$, respectively. Empirical TPR and the formal privacy budget measure different properties.

\section{Communication and Computational Cost}
\label{subsec:cost_analysis}

\noindent\textbf{Uplink accounting.} Client $k$ uploads $B_k$ mixed features of dimension $d$ and an affine classifier with $C(d+1)$ parameters. At 32-bit precision, the payload size in MiB is
\begin{equation}
    S_k^{\mathrm{MiB}}
    = \frac{4\bigl[B_kd+C(d+1)\bigr]}{2^{20}}.
    \label{eq:supp_payload_mib}
\end{equation}
Here, $B_k$ is the realized mixture count and $B_{\max}$ is its per-client cap. \eqref{eq:supp_payload_mib} excludes metadata and the initial distribution of the shared encoder. Table~\ref{tab:cost_analysis} gives analytical per-client costs. Table~\ref{tab:runtime} reports measured total uplink across all clients.

\begin{table}[t]
\centering
\caption{Analytical per-client uplink for $d=512$, $C=100$, and 32-bit values. Let $H=C(d+1)$ denote the affine-head parameter count. Payloads exclude metadata, class counts, and indices.}
\label{tab:cost_analysis}
\footnotesize
\setlength{\tabcolsep}{3pt}
\begin{tabular*}{\columnwidth}{@{\extracolsep{\fill}}lcr@{}}
\toprule
Payload & Scalars & MiB \\
\midrule
Class means (all $C$ classes) & $Cd$ & 0.1953 \\
Affine head (one round) & $H$ & 0.1957 \\
Fed3R (dense) & $d^2+dC$ & 1.1953 \\
Fed3R (upper triangle) & $d(d+1)/2+dC$ & 0.6963 \\
FedLatMix ($B_k=500$) & $500d+H$ & 1.1723 \\
FedLatMix ($B_k=1000$) & $1000d+H$ & 2.1488 \\
FedLatMix ($B_k=8000$) & $8000d+H$ & 15.8207 \\
\bottomrule
\end{tabular*}
\end{table}

\begin{table*}[t]
\centering
\caption{Measured runtime, peak memory, and total uplink on CIFAR-100 with ResNet-18 ($K=10$, $\alpha=0.01$, 32-bit precision) on an NVIDIA RTX PRO 6000 Blackwell Max-Q GPU. Client time is the mean per participating client and excludes frozen-encoder feature extraction. Synthesis is included in client time. Paired entries follow the variant order shown.}
\label{tab:runtime}
\footnotesize
\setlength{\tabcolsep}{4pt}
\begin{tabular*}{\textwidth}{@{\extracolsep{\fill}}lccccc@{}}
\toprule
Method & Client (s) & Payload synthesis & Server (s) & Peak memory (MB) & Total uplink (MiB) \\
\midrule
FedNCM~\cite{legate2023guiding} & $0.39$ & $<0.01$~s & $0.04$ & $440.3$ & $0.43$ \\
Fed3R~\cite{fani2024accelerating} & $<0.01$ & $<0.01$~s & $0.03$ & $443.8$ & $6.96$ \\
Fed3R-RF ($D=2048/4096$)~\cite{fani2024accelerating} & $0.01$ & $0.01$~s & $0.02/0.05$ & $643.2/884.7$ & $87.85/335.70$ \\
FedCOF (means, $M=1/2$)~\cite{goswami2026covariances} & $0.19/0.91$ & $0.19/0.91$~s & $1.13/0.89$ & $462.1/468.4$ & $0.43/0.73$ \\
FedCOF-FullCov ($M=1/2$)~\cite{goswami2026covariances} & $0.10/1.22$ & $0.10/1.22$~s & $1.47/1.38$ & $654.5/654.8$ & $111.15/111.43$ \\
FedCGS~\cite{guan2025capture} & $0.18$ & $0.18$~s & $0.02$ & $452.5$ & $111.15$ \\
GH-OFL (closed-form / synth.\ KD)~\cite{turazza2026gaussian} & $0.01$ & $0.01$~s & $0.05/0.88$ & $544.9/651.3$ & $111.15$ \\
FedPFT (diagonal / full)~\cite{beitollahi2024parametric} & $0.12/0.17$ & $0.12/0.17$~s & $0.74/0.67$ & $564.9/567.9$ & $0.86/111.15$ \\
FALCON (multi-scale AR transformer)~\cite{liu2026feature} & $3.78$ & $3.34$~s & $3.14$ & $836.3$ & $158.21$ \\
\midrule
\textbf{FedLatMix} ($B_{\max}=500$) & $0.46$ & $0.12$~ms & $0.22$ & $519.0$ & $11.72$ \\
\textbf{FedLatMix} ($B_{\max}=8000$) & $0.44$ & $1.82$~ms & $3.13$ & $837.6$ & $158.21$ \\
\bottomrule
\end{tabular*}
\end{table*}
\begin{figure}[t]
\centering
\includegraphics[width=\columnwidth]{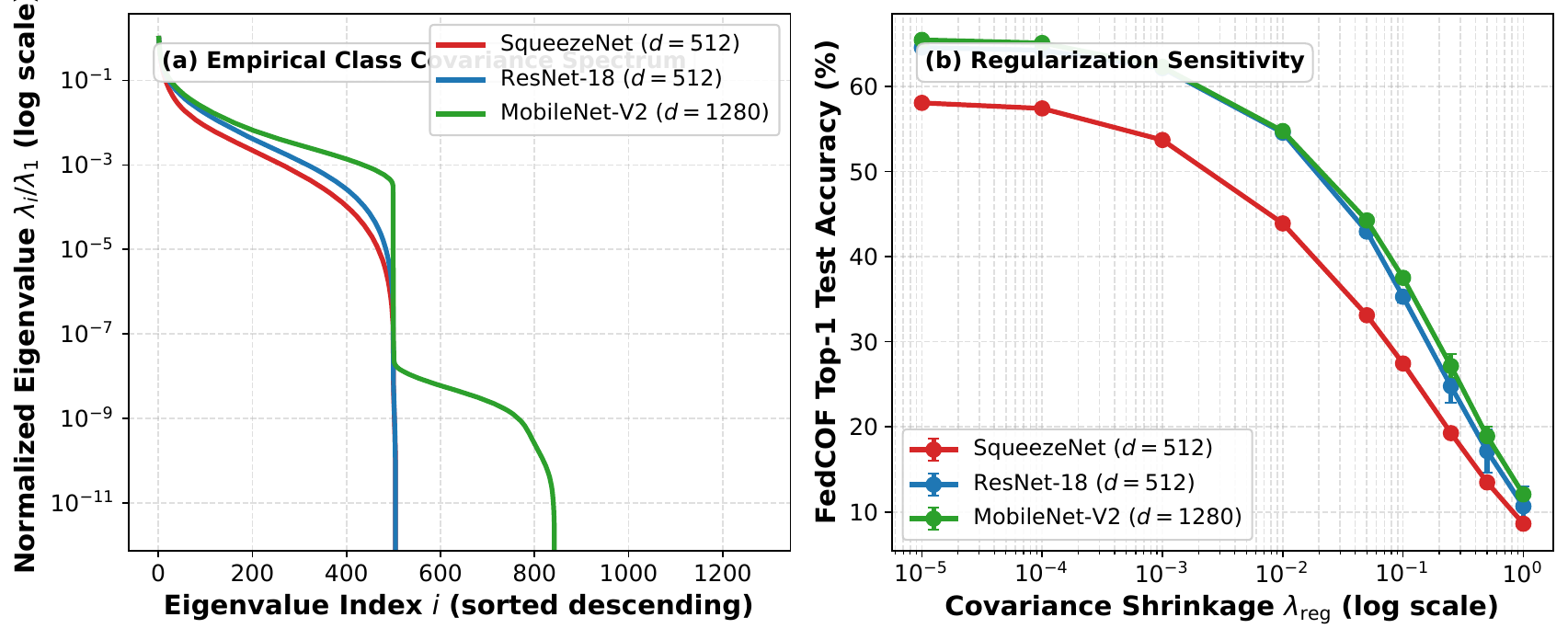}
\caption{Covariance eigenvalue spectra (left) and accuracy across shrinkage settings (right) on CIFAR-100 with SqueezeNet, ResNet-18, and MobileNetV2 ($\alpha=0.01$).}
\label{fig:covariance_diagnostics}
\end{figure}

FedNCM and standard FedCOF transmit class means and counts. FedCOF estimates covariance information at the server, whereas our FedCOF-FullCov adaptation transmits covariance estimates. Fed3R aggregates second-order feature statistics and feature--label sums. At $B_k=8000$, FedLatMix uses approximately $81$ times the storage of $C$ dense class means. At $B_k=500$, its analytical payload is close to ($1.9\%$ smaller than) the dense Fed3R reference. In the measured ten-client experiment, however, FedLatMix at $B_{\max}=500$ uses $11.72$~MiB of total uplink, compared with $6.96$~MiB for Fed3R. This difference arises because our serialized Fed3R implementation exploits the symmetry of the feature Gram matrix $Z_k^\top Z_k\in\mathbb{R}^{d\times d}$ and uploads only its upper triangle ($\frac{d(d+1)}{2}$ scalars) together with the dense feature--label matrix $Z_k^\top Y_k\in\mathbb{R}^{d\times C}$ ($dC$ scalars), totaling $0.6963$~MiB per client ($6.96$~MiB across $K=10$ clients; analogously, Fed3R-RF transmits $\frac{D(D+1)}{2}+DC$ scalars per client, giving $87.85$~MiB at $D=2048$ and $335.70$~MiB at $D=4096$). Similarly, per-class statistical baselines (FedNCM, FedCOF, FedCGS, GH-OFL, and FedPFT) transmit summaries only for locally observed classes ($\approx 221$ client--class pairs across $K=10$ clients at $\alpha=0.01$), using upper-triangular storage for full covariance matrices ($111.15$~MiB total). Figure~3 of the main paper compares accuracy at the measured uplink costs.

For full-model FedAvg with $P$ transmitted 32-bit parameters, each participating client uploads $4P$ bytes per round, or $4PR$ bytes over $R$ rounds of full participation. Head-only FedAvg uploads $4C(d+1)$ bytes per participating client per round.

\noindent\textbf{Client and server computation.} Each client runs the frozen encoder once per training example. Counting a multiplication and an addition as two FLOPs, the affine forward pass and weight-gradient computation together cost approximately $4Cd$ FLOPs per example per local epoch ($204{,}800$ for $d=512$ and $C=100$), excluding loss evaluation, bias operations, and optimizer updates. Each midpoint requires $d$ additions and $d$ multiplications by $1/2$, or $2d=1024$ FLOPs at $d=512$. For $B=\sum_{k=1}^{K}B_k$ mixtures, server-side target generation costs $\mathcal{O}(BCd)$ and $T_s$ epochs of global classifier training cost $\mathcal{O}(T_sBCd)$. Storing the mixtures and soft targets requires $\mathcal{O}(Bd)$ and $\mathcal{O}(BC)$ memory, respectively.

\begin{table*}[t]
\centering
\caption{Sensitivity on CIFAR-100 with ResNet-18. Defaults are $K=10$, $\alpha=0.01$, $B_{\max}=8000$, $\gamma=0.05$, $\lambda=0.5$, and $\tau=1$. Values follow the order of the listed configurations. Uplink is summed across clients.}
\label{tab:sensitivity}
\small
\resizebox{\textwidth}{!}{%
\begin{tabular}{p{0.18\textwidth}p{0.44\textwidth}cc}
\toprule
Factor & Evaluated configuration & Accuracy (\%) & Total uplink (MiB) \\
\midrule
Mixing coefficient $\lambda$ & $\lambda=0.10$ / $0.25$ / $0.50$ (default) / $0.75$ / $\mathrm{Unif}(0,1)$ / $\mathrm{Beta}(0.5,0.5)$ & $65.36$ / $65.50$ / $65.81$ / $65.84$ / $67.36$ / $\mathbf{67.52}$ & $158.21$ \\
Pair-selection policy & Class-agnostic (default) / Within-class ($y_{k,i}=y_{k,j}$) / Between-class ($y_{k,i}\neq y_{k,j}$) & $65.81\pm0.36$ / $\mathbf{66.57\pm0.08}$ / $65.61\pm0.10$ & $158.21$ \\
Pair replacement & With replacement ($0.05\%$ collisions, $1.82$~ms) / Without replacement ($7.08$~ms) & $65.81\pm0.36$ / $\mathbf{65.87\pm0.33}$ & $158.21$ \\
Budget cap $B_{\max}$ & $B_{\max}\in\{100, 250, 500, 1000, 2000, 4000, 8000, 10000\}$ & $35.89$ / $48.26$ / $55.24$ / $59.78$ / $62.83$ / $64.84$ / $65.81$ / $\mathbf{66.06}$ & $3.91$--$197.27$ \\
Budget fraction $\gamma$ & Capped ($\gamma=0.01$ / $0.05$, $\bar{B}_k=8000$) vs.\ Uncapped ($\gamma=0.01$, $\bar{B}_k=131{,}468$) & $65.81\pm0.36$ / $65.81\pm0.36$ vs.\ $\mathbf{66.28\pm0.29}$ & $158.21$ vs.\ $2569.69$ \\
Distillation temp.\ $\tau$ & $\tau=0.5$ ($\bar{w}=0.874$) / $1.0$ ($\bar{w}=0.748$) / $2.0$ ($\bar{w}=0.494$) / $4.0$ ($\bar{w}=0.156$) & $\mathbf{66.17\pm0.10}$ / $65.81\pm0.36$ / $64.38\pm0.62$ / $62.34\pm0.52$ & $158.21$ \\
Client weighting & Payload-weighted (default) vs.\ Sample-count ($N_k/\sum_\ell N_\ell$) weighted & $65.81\pm0.36$ vs.\ $\mathbf{65.95\pm0.31}$ & $158.21$ \\
Teacher target rule & Source-client teacher $C_k$ (default) vs.\ All-client uniform / conf.\ ensemble & $\mathbf{65.81\pm0.36}$ vs.\ $48.04\pm0.50$ / $49.44\pm0.73$ & $158.21$ \\
LR-retuned weighting & Midpoints: Uniform ($w=1$) / Confidence ($w$) / Mean-rescaled ($\bar{w}=1$) at best LR & $65.67\pm0.29$ / $\mathbf{65.81\pm0.36}$ / $\mathbf{65.81\pm0.36}$ & $158.21$ \\
Label heterogeneity & $\alpha=0.01$ / $0.05$ / $0.10$ / $1.00$ / IID partition & $65.81$ / $66.23$ / $66.36$ / $67.16$ / $\mathbf{67.43}$ & $158.21$ \\
Federation scale $K$ & $K\in\{5, 10, 20, 50, 100\}$ under fixed total budget ($B_{\mathrm{tot}}=80{,}000$) & $\mathbf{66.45}$ / $65.81$ / $65.03$ / $64.51$ / $64.42$ & $151.7$--$160.2$ \\
\bottomrule
\end{tabular}}
\end{table*}
\begin{figure*}[t]
\centering
\begin{minipage}{0.48\textwidth}
\centering
\includegraphics[width=\linewidth]{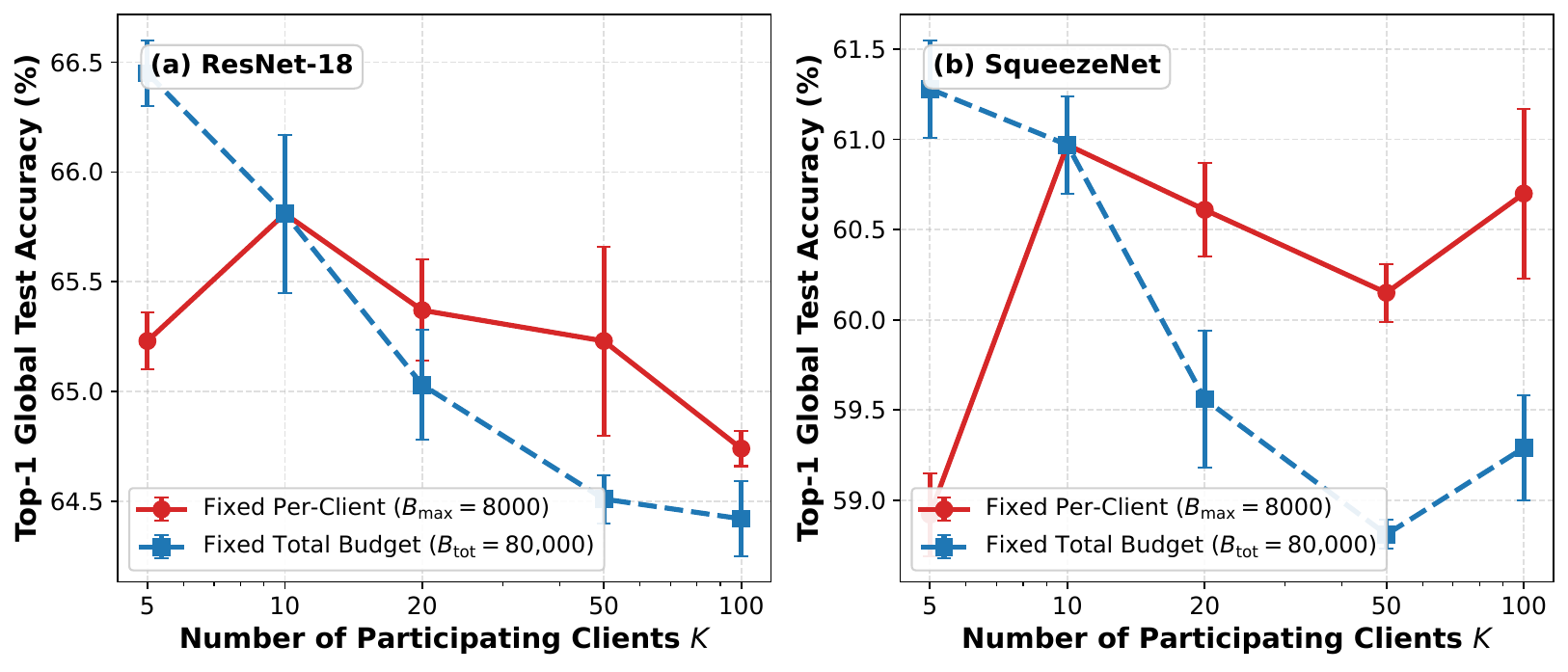}
\end{minipage}\hfill
\begin{minipage}{0.48\textwidth}
\centering
\includegraphics[width=\linewidth]{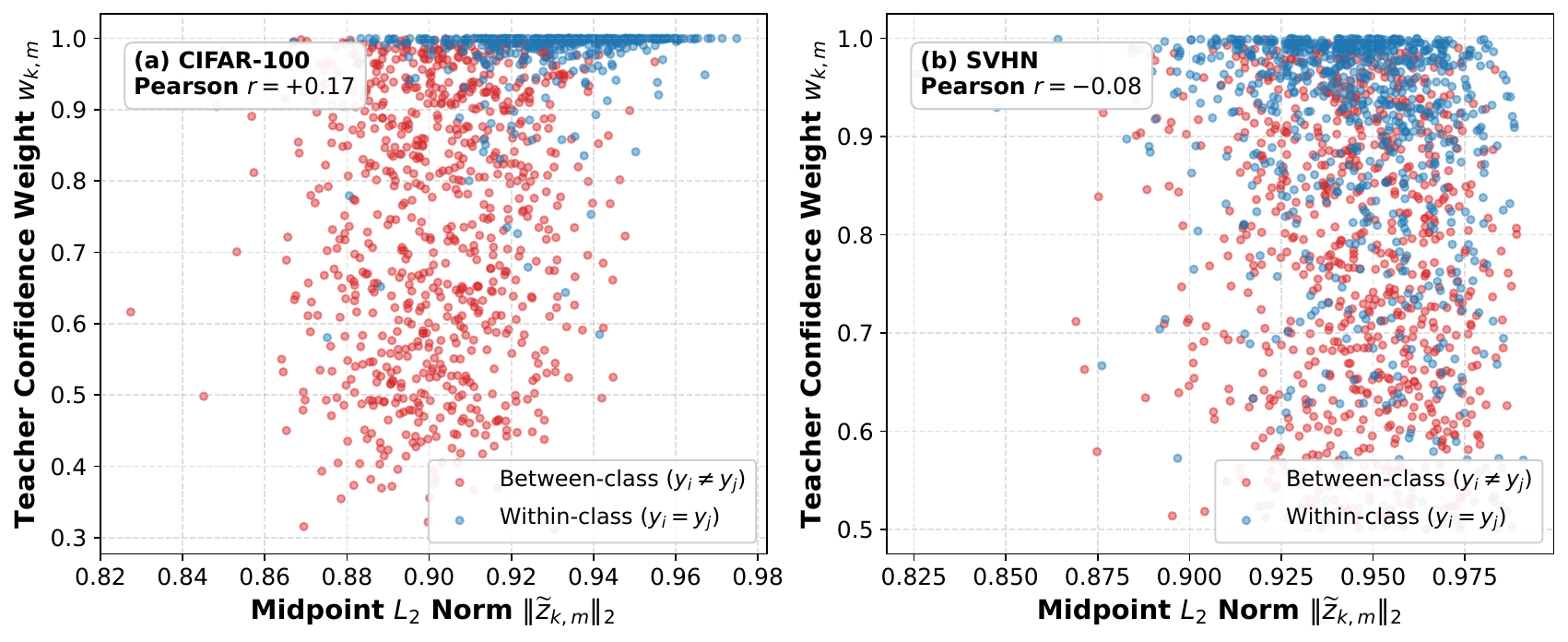}
\end{minipage}
\caption{Left: CIFAR-100 accuracy as federation size varies under a per-client cap of $8000$ or a federation-wide cap of $80{,}000$ mixtures ($\alpha=0.01$). Right: midpoint norm and teacher confidence for within- and between-class pairs. Their correlations are $r=0.17$ on CIFAR-100 and $r=-0.08$ on SVHN.}
\label{fig:budget_scale}
\end{figure*}

\section{Additional Results, Ablations and Failure Analysis}
\label{sec:additional_ablations}

We evaluate sensitivity to mixing and distillation settings, federation size, and encoder choice. Unless specified otherwise, the ablations use CIFAR-100 with ResNet-18, $K=10$, and $\alpha=0.01$.

\noindent\textbf{Implementation details and benchmark protocols.} The default setup and implementation details are discussed in Section \ref{sec:appendix_protocol}. Here we explain details about benchmarks and their protocols for our ablation studies. On CIFAR-100 with ResNet-18, FedLatMix reaches $65.81\%$ with the 80-epoch ablation schedule (batch size $1024$, server learning rate $0.008$; Table~2 of the main paper) and $67.17\%$ with the validation-selected 250-epoch schedule (batch size $256$, server learning rate $0.001$) in Table~1 of the main paper. Fed3R reaches $63.88\%$ with row-normalized classifier weights and ridge penalty $1$ (Table~2 of the main paper), compared with $53.09\%$ without row normalization at penalty $300$ (Table~1 of the main paper). Standard FedCOF transmits class means and counts ($0.43$~MiB total; Table~2 of the main paper and Table~\ref{tab:runtime}) and reaches $56.58\%$ with tuned shrinkage (Table~1 and Table~2 of the main paper). Our FedCOF-FullCov adaptation transmits covariance estimates ($111.15$~MiB total uplink; Table~2 of the main paper and Table~\ref{tab:runtime}) and reaches $35.28\%$ at shrinkage $0.1$ (see also Fig.~\ref{fig:covariance_diagnostics} for the shrinkage sweep). These configurations change several factors across benchmarks. For the ten-client CIFAR-100 partitions, $N_k\in[2875,7349]$, so $\lfloor0.05\binom{N_k}{2}\rfloor\geq206{,}568$ and all clients attain each tested finite cap up to $10{,}000$.

Table~\ref{tab:sensitivity} summarizes one-factor sensitivity results across mixing, sampling, budget, and distillation choices on CIFAR-100 with ResNet-18. The largest mean accuracy among the tested mixing rules is $67.52\%$ for $\lambda\sim\mathrm{Beta}(0.5,0.5)$. Among fixed coefficients, $\lambda=0.75$ reaches $65.84\%$ and the default midpoint reaches $65.81\%$. Complementary coefficients induce the same mixture distribution if endpoint order is randomized symmetrically. Client- and server-generated targets agree when both evaluate the same head on the same feature at the same temperature and precision. Sending the head saves uplink when $B_k>d+1$. 

\begin{table*}[t]
\centering
\caption{Federation scaling on CIFAR-100 at $\alpha=0.01$ with 80 server epochs. The nominal total cap is $B_{\mathrm{tot}}=80{,}000$. The realized count is $B=\sum_k B_k$. Excluded counts refer to clients with $B_k=0$. The fallback assigns one mixture to a zero-budget client when $N_k\geq2$ and the allocated cap permits it. Each active client's accuracy is $\mathrm{Acc}_k=\sum_c (n_{k,c}/N_k)\,\mathrm{Acc}_{\mathrm{test}}(c)$, and Worst-10\% Client Acc is the mean of the lowest $m=\max(1,\lceil 0.10\,K_{\mathrm{active}}\rceil)$ active clients ($m=1$ at $K=5,10$; $m=2,5,10$ at $K=20,50,100$).}
\label{tab:scaling_diagnostics}
\small
\resizebox{\textwidth}{!}{%
\begin{tabular}{lcllccccc}
\toprule
Backbone & $K$ & Budget Regime & Small-Client Rule & Realized $B$ & Uplink (MiB) & Excluded ($B_k=0$) & Global Acc (\%) & Worst-10\% Client Acc (\%) \\
\midrule
ResNet-18 & 5 & Total cap ($80\text{k}$) & Default & 80,000 & 157.2 & 0.0 & $\mathbf{66.45\pm0.15}$ & $\mathbf{61.58\pm1.24}$ \\
ResNet-18 & 10 & Total cap ($80\text{k}$) & Default & 80,000 & 158.2 & 0.0 & $65.81\pm0.36$ & $60.84\pm1.84$ \\
ResNet-18 & 20 & Total cap ($80\text{k}$) & Default & 80,000 & 160.2 & 0.0 & $65.03\pm0.25$ & $52.28\pm3.18$ \\
ResNet-18 & 50 & Total cap ($80\text{k}$) & Default & 75,855 & 157.9 & 0.0 & $64.51\pm0.11$ & $50.26\pm1.60$ \\
ResNet-18 & 100 & Total cap ($80\text{k}$) & Default & 67,754 & 151.7 & 1.0 & $64.42\pm0.17$ & $49.10\pm1.28$ \\
ResNet-18 & 100 & Total cap ($80\text{k}$) & \textbf{Non-Zero Fallback} & 67,755 & 151.8 & \textbf{0.0} & $\mathbf{64.52\pm0.27}$ & $\mathbf{49.22\pm1.09}$ \\
ResNet-18 & 100 & Client cap ($8\text{k}$) & \textbf{Non-Zero Fallback} & 471,416 & 940.2 & \textbf{0.0} & $\mathbf{64.97\pm0.30}$ & $\mathbf{49.37\pm1.72}$ \\
\midrule
SqueezeNet & 5 & Total cap ($80\text{k}$) & Default & 80,000 & 157.2 & 0.0 & $\mathbf{61.28\pm0.27}$ & $\mathbf{56.11\pm2.10}$ \\
SqueezeNet & 10 & Total cap ($80\text{k}$) & Default & 80,000 & 158.2 & 0.0 & $60.97\pm0.27$ & $53.64\pm2.26$ \\
SqueezeNet & 100 & Total cap ($80\text{k}$) & \textbf{Non-Zero Fallback} & 67,755 & 151.8 & \textbf{0.0} & $59.35\pm0.25$ & $42.53\pm0.61$ \\
SqueezeNet & 100 & Client cap ($8\text{k}$) & \textbf{Non-Zero Fallback} & 471,416 & 940.2 & \textbf{0.0} & $60.64\pm0.37$ & $43.78\pm1.32$ \\
\bottomrule
\end{tabular}}
\end{table*}

\noindent\textbf{Federation scaling and midpoint geometry.} The first two panels of Figure~\ref{fig:budget_scale} (ResNet-18 and SqueezeNet) and Table~\ref{tab:scaling_diagnostics} compare global accuracy and worst-10\% client accuracy across \textbf{federation sizes} $K\in\{5,10,20,50,100\}$ on CIFAR-100 ($\alpha=0.01$) under both the federation-wide cap ($B_{\mathrm{tot}}=80{,}000$) and the per-client cap ($B_{\max}=8000$), as well as the non-zero fallback rule for clients with $B_k=0$. Under the total cap, the realized mixture count drops from $80{,}000$ ($K\leq20$) to $67{,}754$ at $K=100$ under the default rule, so the observed accuracy decline reflects both federation size and realized mixture count. Each non-empty client's accuracy is evaluated as the local class-frequency-weighted test accuracy $\mathrm{Acc}_k=\sum_c (n_{k,c}/N_k)\,\mathrm{Acc}_{\mathrm{test}}(c)$, and worst-10\% client accuracy is the mean of the lowest $m=\max(1,\lceil 0.10\,K_{\mathrm{active}}\rceil)$ active clients (i.e., the single worst client at $K=5$ and $K=10$, and the mean of the lowest $2$, $5$, and $10$ clients at $K=20,50,100$). The last two panels of Figure~\ref{fig:budget_scale} (CIFAR-100 and SVHN) show the relationship between midpoint $\ell_2$ norm and teacher confidence for within- and between-class pairs on CIFAR-100 ($r=0.17$) and SVHN ($r=-0.08$).

\noindent\textbf{Choice of server learning rate.} Server learning rate was chosen using grid search hyperparameter tuning as discussed in Section \ref{sec:appendix_hyperparams}. 

\noindent\textbf{Covariance conditioning in FedCOF.}
Figure~\ref{fig:covariance_diagnostics} reports effective ranks of $61.6$, $90.2$, and $116.0$ and condition numbers of $3.42\times10^8$, $2.72\times10^8$, and $2.61\times10^8$ for SqueezeNet, ResNet-18, and MobileNetV2, respectively. Unit normalization fixes the trace of the uncentered second moment at one. For unit features with empirical mean $\bar z$, the centered covariance with divisor $N$ has trace $1-\|\bar z\|_2^2$. In the covariance diagnostic, reducing shrinkage from $10^{-1}$ to $10^{-5}$ raises accuracy from $27.44\%$ to $58.06\pm0.05\%$ on SqueezeNet and from $35.28\%$ to $64.56\pm0.47\%$ on ResNet-18. The observed performance is therefore sensitive to shrinkage. Effective rank alone cannot explain the accuracy gap.

\noindent\textbf{SVHN failure analysis.} 
In the primary SVHN benchmark, FedLatMix leads Fed3R on SqueezeNet, while Fed3R leads on ResNet-18 and MobileNetV2. Under the paired ablation protocol, Fed3R leads on all three encoders (Table~\ref{tab:svhn_diagnostics}). Centralized linear probes reach $71.11\%$, $64.33\%$, and $65.59\%$, respectively. Ten of 30 client instances observe a single digit. On ResNet-18, local teachers average $15.28\%$ global test accuracy and $74.6\%$ expected calibration error. Their mean confidence on between-class mixtures is $0.787$. Midpoint distillation reaches $59.14\%$, compared with $59.57\%$ for unmixed distillation and $63.17\%$ for Fed3R. These observations suggest that both encoder choice and teacher quality matter. 

\begin{table}[t]
\centering
\caption{SVHN accuracy (\%) at $K=10$ and $\alpha=0.01$. Standard deviations are shown where available. The last two rows show the paired-ablation and primary-benchmark means, in that order. Local-teacher expected calibration error is $74.6\%$ on ResNet-18 and $75.8\%$ on MobileNet.}
\label{tab:svhn_diagnostics}
\small
\resizebox{\columnwidth}{!}{%
\begin{tabular}{lccc}
\toprule
Model / diagnostic control & SqueezeNet & ResNet-18 & MobileNet \\
\midrule
Centralized linear probe (reference) & $71.11\pm0.06$ & $64.33\pm0.10$ & $65.59\pm0.12$ \\
Local heads: global-test mean & $15.81\pm1.71$ & $15.28\pm1.67$ & $15.94\pm1.82$ \\
Local-teacher ensemble & $13.53\pm6.91$ & $12.20\pm5.94$ & $13.10\pm6.12$ \\
Unmixed-feature distillation & $66.36\pm0.44$ & $59.57\pm1.10$ & $61.42\pm0.65$ \\
Midpoints, unweighted KL ($w=1$) & $65.85\pm0.31$ & $59.56\pm0.99$ & $60.94\pm0.87$ \\
Renormalized midpoints, confidence KL & $66.10\pm0.29$ & $59.23\pm1.06$ & $60.82\pm0.87$ \\
Within-class midpoints ($y_{k,i}=y_{k,j}$), conf.\ KL & $66.39\pm0.15$ & $59.40\pm0.89$ & $61.00\pm0.26$ \\
FALCON (multi-scale AR transformer)~\cite{liu2026feature} & --- & $15.18\pm14.70$ & --- \\
GH-OFL (closed-form / synth.\ KD)~\cite{turazza2026gaussian} & --- & $39.32$ / $24.53$ & --- \\
FedLatMix (paired 3-seed / Table~1) & $65.98$ / $\mathbf{68.91}$ & $59.14$ / $61.19$ & $60.68$ / $62.96$ \\
Fed3R~\cite{fani2024accelerating} (paired 3-seed / Table~1) & $\mathbf{69.23}$ / $61.41$ & $\mathbf{63.17}$ / $\mathbf{67.61}$ & $\mathbf{64.13}$ / $\mathbf{70.88}$ \\
\bottomrule
\end{tabular}}
\end{table}
\begin{table}[t]
\centering
\caption{Top-1 accuracy (mean $\pm$ SD, \%) with a frozen ImageNet-pretrained ViT-B/16 ($d=768$, $K=10$). Bold denotes the highest mean within each dataset and column.}
\label{tab:generalization}
\small
\resizebox{\columnwidth}{!}{%
\begin{tabular}{llccc}
\toprule
Dataset & Method & $\alpha=0.01$ & $\alpha=0.05$ & $\alpha=0.10$ \\
\midrule
\multirow{5}{*}{\textbf{CIFAR-100}}
& FedNCM~\cite{legate2023guiding} & $70.14\pm0.00$ & $70.14\pm0.00$ & $70.14\pm0.00$ \\
& Fed3R~\cite{fani2024accelerating} & $76.84\pm0.00$ & $76.84\pm0.00$ & $76.84\pm0.00$ \\
& FedCOF~\cite{goswami2026covariances} & $72.97\pm0.21$ & $74.28\pm0.22$ & $74.60\pm0.24$ \\
& FedPFT~\cite{beitollahi2024parametric} & $71.73\pm0.25$ & $71.98\pm0.34$ & $71.99\pm0.09$ \\
& \textbf{FedLatMix (Ours)} & $\mathbf{79.14\pm0.39}$ & $\mathbf{79.74\pm0.09}$ & $\mathbf{80.00\pm0.20}$ \\
\midrule
\multirow{5}{*}{\textbf{CUB-200}}
& FedNCM~\cite{legate2023guiding} & $60.80\pm0.00$ & $60.80\pm0.00$ & $60.80\pm0.00$ \\
& Fed3R~\cite{fani2024accelerating} & $\mathbf{74.37\pm0.00}$ & $74.37\pm0.00$ & $74.37\pm0.00$ \\
& FedCOF~\cite{goswami2026covariances} & $70.10\pm0.70$ & $71.92\pm0.28$ & $72.25\pm0.21$ \\
& FedPFT~\cite{beitollahi2024parametric} & $64.53\pm0.29$ & $65.60\pm0.44$ & $66.11\pm0.35$ \\
& \textbf{FedLatMix (Ours)} & $73.98\pm0.60$ & $\mathbf{74.55\pm0.14}$ & $\mathbf{75.04\pm0.12}$ \\
\bottomrule
\end{tabular}}
\end{table}
\begin{table}[t]
\centering
\caption{Expanded comparison on CUB-200 with ResNet-18 ($K=10$, $\alpha=0.01$, three paired seeds). The upper block uses the 80-epoch paired ablation protocol; the bottom block lists primary-benchmark references from Table~1 of the main paper.}
\label{tab:cub200_expanded}
\small
\resizebox{\columnwidth}{!}{%
\begin{tabular}{lccc}
\toprule
Method & Accuracy (\%) & Total uplink (MiB) & Client time (s) \\
\midrule
FedCOF-FullCov (fixed shrinkage)~\cite{goswami2026covariances} & $31.93\pm0.22$ & $198.66$ & $0.27$ \\
FALCON (multi-scale AR transformer)~\cite{liu2026feature} & $47.01\pm1.07$ & $139.44$ & $0.60$ \\
FedPFT (diagonal covariance)~\cite{beitollahi2024parametric} & $60.10\pm0.66$ & $1.54$ & $0.18$ \\
GH-OFL (closed-form)~\cite{turazza2026gaussian} & $60.41\pm0.00$ & $198.66$ & $<0.01$ \\
\textbf{FedLatMix ($B_{\max}=2000$, 80-ep)} & $61.79\pm0.27$ & $42.98$ & $0.09$ \\
\textbf{FedLatMix ($B_{\max}=4000$, 80-ep)} & $\mathbf{62.26\pm0.18}$ & $80.65$ & $0.09$ \\
\textbf{FedLatMix ($B_{\max}=8000$, 80-ep)} & $61.42\pm0.98$ & $139.44$ & $0.07$ \\
\midrule
FedCOF (standard, tuned shrinkage; Table~1)~\cite{goswami2026covariances} & $55.28\pm0.45$ & $0.77$ & $0.25$ \\
\textbf{FedLatMix ($B_{\max}=8000$, 250-ep; Table~1)} & $\mathbf{65.70\pm0.61}$ & $139.44$ & $0.09$ \\
\bottomrule
\end{tabular}}
\end{table}
\begin{table}[t]
\centering
\caption{Validation-selected FedLatMix configurations from the $24$-point exhaustive grid search (seed $42$) for the primary benchmark at $\alpha=0.01$, $B_{\max}=8000$, $\gamma=0.05$, and $\lambda=0.5$. LR denotes learning rate. Across $\alpha\in\{0.05,0.10\}$, the server LR is identical in all $54$ settings, with identical full tuples on CUB-200, SVHN, and STL-10 (ResNet-18) and occasional $\tau$ or client-LR adjustments on the remaining settings (all $54$ tuples are provided in the supplementary code).}
\label{tab:hyperparams}
\small
\resizebox{\linewidth}{!}{
\begin{tabular}{@{}llcccc@{}}
\toprule
Dataset & Encoder & Client LR & Server LR & Server epochs & $\tau$ \\
\midrule
CIFAR-10  & SqueezeNet 1.1 & 0.05 & $10^{-3}$ & 500 & 1 \\
          & ResNet-18      & 0.05 & $10^{-3}$ & 250 & 1 \\
          & MobileNetV2    & 0.01 & $10^{-3}$ & 250 & 1 \\
\addlinespace
CIFAR-100 & SqueezeNet 1.1 & 0.05 & $10^{-3}$ & 250 & 1 \\
          & ResNet-18      & 0.01 & $10^{-3}$ & 250 & 1 \\
          & MobileNetV2    & 0.05 & $10^{-3}$ & 250 & 1 \\
\addlinespace
CUB-200   & SqueezeNet 1.1 & 0.05 & $10^{-4}$ & 500 & 1 \\
          & ResNet-18      & 0.05 & $10^{-4}$ & 250 & 1 \\
          & MobileNetV2    & 0.05 & $10^{-4}$ & 250 & 1 \\
\addlinespace
STL-10    & SqueezeNet 1.1 & 0.01 & $10^{-4}$ & 500 & 2 \\
          & ResNet-18      & 0.05 & $10^{-4}$ & 250 & 1 \\
          & MobileNetV2    & 0.01 & $10^{-4}$ & 250 & 1 \\
\addlinespace
SVHN      & SqueezeNet 1.1 & 0.05 & $10^{-3}$ & 500 & 1 \\
          & ResNet-18      & 0.05 & $10^{-3}$ & 500 & 1 \\
          & MobileNetV2    & 0.05 & $10^{-3}$ & 500 & 1 \\
\addlinespace
FMNIST    & SqueezeNet 1.1 & 0.05 & $10^{-3}$ & 500 & 1 \\
          & ResNet-18      & 0.05 & $10^{-3}$ & 500 & 2 \\
          & MobileNetV2    & 0.01 & $10^{-3}$ & 500 & 2 \\
\bottomrule
\end{tabular}}
\end{table}
\begin{table}[t]
\centering
\caption{FedLatMix training and implementation defaults.}
\label{tab:missing_hyperparams}
\small
\begin{tabular*}{\columnwidth}{@{\extracolsep{\fill}}p{0.38\columnwidth}p{0.55\columnwidth}@{}}
\toprule
Setting & Value or protocol \\
\midrule
Local SGD & 50 epochs, batch size 64, momentum $0.9$, weight decay $10^{-4}$ \\
Primary server training & Batch size 256, zero weight decay \\
Adam parameters & $\beta_1=0.9$, $\beta_2=0.999$, $\epsilon_{\mathrm{Adam}}=10^{-8}$ \\
Initialization and schedule & Kaiming-uniform initialization and constant learning rates \\
Paired runs & Three seeds $\{42,43,44\}$ with matched client partitions across methods \\
Feature normalization & Unit-normalized encoder features and arithmetic midpoints without renormalization \\
Pair sampling & Uniform unordered pairs of distinct local indices, with replacement across draws \\
Hardware and software & Two NVIDIA RTX PRO 6000 Blackwell GPUs and PyTorch 2.11.0 (Torchvision 0.26.0, CUDA 13.0) \\
\bottomrule
\end{tabular*}
\end{table}

\noindent\textbf{Frozen transformer evaluation.}
With a frozen ViT-B/16~\cite{dosovitskiy2020image}, FedLatMix has the highest mean accuracy in five of six settings (Table~\ref{tab:generalization}). On CIFAR-100, it exceeds Fed3R by $2.30$--$3.16$ percentage points. On CUB-200, Fed3R leads by $0.39$ points at $\alpha=0.01$, while FedLatMix leads by $0.18$ and $0.67$ points at $\alpha=0.05$ and $0.10$, respectively.

\noindent\textbf{CUB-200 comparison.} Table~\ref{tab:cub200_expanded} summarizes the paired three-seed CUB-200 comparisons with ResNet-18 at $K=10$ and $\alpha=0.01$. Under the 80-epoch ablation schedule, FedLatMix reaches $61.42\pm0.98\%$ at $B_{\max}=8000$ ($139.44$~MiB total uplink, $0.07$~s mean client time), $61.79\pm0.27\%$ at $B_{\max}=2000$ ($42.98$~MiB), and $62.26\pm0.18\%$ at $B_{\max}=4000$ ($80.65$~MiB, $0.09$~s), compared with $47.01\%$ for FALCON ($0.60$~s mean client time), $60.41\%$ for GH-OFL, and $60.10\%$ for FedPFT. The reported covariance configuration (FedCOF-FullCov) reaches $31.93\%$ at fixed shrinkage. In the primary benchmark (Table~1 of the main paper), FedLatMix reaches $65.70\%$ at 250 epochs and standard FedCOF reaches $55.28\%$ with tuned shrinkage.

\section{Optimization and Hyperparameters}
\label{sec:appendix_hyperparams}

FedLatMix trains each local affine classifier with SGD and the global classifier with Adam~\cite{kingma2014adam}. Hyperparameters for the primary benchmark are selected via a two-stage grid search. First, an initial exploratory sweep on CIFAR-100 with ResNet-18 ($\alpha=0.01$) evaluated client learning rates $\{0.001,0.01,0.05\}$, server learning rates $\{10^{-4},5\times10^{-4},10^{-3}\}$, server epoch counts $\{250,500,1000\}$, and distillation temperatures $\tau\in\{0.5,1,2,4\}$. Because $\tau=4$ consistently degraded accuracy by $4$--$10$ percentage points (e.g., $55.95\%$ at $\tau=4$ versus $61.82\%$ at $\tau=1$) and $1000$ server epochs yielded no gain over $250$--$500$ epochs ($61.41\%$ versus $61.82\%$), we pruned the dominated settings ($\tau=4$, $1000$ epochs, and server learning rate $5\times10^{-4}$). Second, for each of the $54$ $(\text{dataset},\text{encoder},\alpha)$ benchmark settings ($\alpha\in\{0.01,0.05,0.10\}$), we ran an exhaustive $24$-point Cartesian grid search on a single validation seed (seed $42$) over client learning rate $\in\{0.001,0.01,0.05\}$, server learning rate $\in\{10^{-4},10^{-3}\}$, server epochs $\in\{250,500\}$, and temperature $\tau\in\{1,2\}$. For each candidate tuple, we measure top-1 accuracy on the pooled union of all $K$ clients' held-out $10\%$ class-stratified validation splits (Section~\ref{sec:appendix_protocol}), excluding validation examples from local classifier training and mixture construction. The tuple maximizing pooled validation accuracy is then frozen and refit on the full official training split across all three paired runs (seeds $\{42,43,44\}$).

Table~\ref{tab:hyperparams} lists the selected configurations at $\alpha=0.01$; across all $18$ primary $(\text{dataset},\text{encoder})$ pairs, client learning rate $0.001$ was never selected (all chosen values fall in $\{0.01,0.05\}$). Across $\alpha\in\{0.05,0.10\}$, the selected server learning rate matches $\alpha=0.01$ in all $54$ settings; CUB-200, SVHN, and STL-10 (ResNet-18) select identical tuples across all three $\alpha$ values, while CIFAR-10, CIFAR-100, FMNIST, and STL-10 (SqueezeNet/MobileNetV2) occasionally vary only in $\tau$ ($1$ vs.\ $2$) or client learning rate ($0.01$ vs.\ $0.05$). All $54$ per-$\alpha$ configurations are included in the supplementary code release, and Table~\ref{tab:missing_hyperparams} summarizes the remaining training defaults.

\noindent\textbf{Expanded comparisons and ablations.} Unless a sweep varies the setting, FedLatMix uses 80 server epochs, a batch size of 1024, and a server learning rate of $0.008$ in Tables~2 and~3 of the main paper, and Table~\ref{tab:sensitivity} (as well as the 80-epoch scaling and CUB-200 diagnostics in Tables~\ref{tab:scaling_diagnostics} and~\ref{tab:cub200_expanded}). Thus, comparisons with the primary benchmark also reflect differences in batch size and learning rate. Section~\ref{sec:appendix_dp} specifies the separate teacher-training protocol for record-level differential privacy.

{
\small
\renewcommand{\refname}{Additional References}

}

\clearpage